\pdfoutput=1

\newif\ifanonymous\anonymousfalse
\newif\ifrelease\releasetrue

\PassOptionsToPackage{capitalize}{cleveref}
\documentclass[twocolumn]{sharpa}

\usepackage{graphicx}
\usepackage{xcolor}
\usepackage{amsmath,amssymb}
\usepackage{amsthm}
\usepackage{array}
\usepackage{booktabs}
\usepackage{siunitx}
\usepackage{xspace}
\usepackage{seqsplit}
\usepackage{algorithm}
\usepackage{algpseudocode}
\algrenewcommand\alglinenumber[1]{\footnotesize #1}

\ifdefined\ifanonymous\else\expandafter\newif\csname ifanonymous\endcsname\anonymoustrue\fi
\ifdefined\ifrelease\else\expandafter\newif\csname ifrelease\endcsname\releasefalse\fi

\newcolumntype{L}[1]{>{\raggedright\arraybackslash}p{#1}}

  \newcommand{\papertitle}{TACT: Tactile Adaptive Control by Tuning Generative Noise for Dexterous Hands}
  \newcommand{\papertitlebreak}{TACT: Tactile Adaptive Control by Tuning\\ Generative Noise for Dexterous Hands}

\definecolor{dialblue}{HTML}{397DB7}
\colorlet{dialtint}{dialblue!14}
\makeatletter
\newcommand{\algshade}[1]{\setlength{\fboxsep}{1pt}\colorbox{dialtint}{\parbox[t]{\dimexpr\linewidth-\ALG@thistlm-2\fboxsep\relax}{\strut#1\strut}}}
\makeatother

\newcommand{\authorblock}{%
  \author[1,2,*]{\href{https://jingliangli.com/}{\textcolor{black}{Jingliang~Li}}}%
  \author[2,*]{\href{https://jiajindou.com/}{\textcolor{black}{Jindou~Jia}}}%
  \author[1,*]{\href{https://si-lhouette.github.io/}{\textcolor{black}{Yuman~Gao}}}%
  \author[2]{\href{https://scholar.google.com/citations?user=xrXqa8AAAAAJ}{\textcolor{black}{Jiahua~Dong}}}%
  \author[2]{Yuxuan~Hu}%
  \author[2]{\href{https://morpheus-an.github.io/}{\textcolor{black}{Tuo~An}}}%
  \author[1]{\href{https://moonsliu.github.io/}{\textcolor{black}{Jinpeng~Liu}}}%
  \author[1,2]{Daoyuan~Zhu}%
  \author[2]{\href{https://blyu413.github.io/}{\textcolor{black}{Bofan~Lyu}}}%
  \author[2]{Jiayi~Li}%
  \author[2,\dagger]{\href{https://marsyang.site/}{\textcolor{black}{Jianfei~Yang}}}%
  \affiliation[1]{Sharpa Robotics}%
  \affiliation[2]{Nanyang Technological University}%
  \contribution[*]{Equal contribution}%
  \contribution[\dagger]{Corresponding author}}
\newcommand{\authornames}{Jingliang Li, Jindou Jia, Yuman Gao, Jiahua Dong, Yuxuan Hu, Tuo An, Jinpeng Liu, Daoyuan Zhu, Bofan Lyu, Jiayi Li, Jianfei Yang}

\newcommand{\projecturl}{https://jingliangli.com/TACT/}

  \newcommand{\methodname}{TACT\xspace}
\newcommand{\oursshort}{\methodname}
\newcommand{\condnav}{steered force-conditioned policy\xspace}
\newcommand{\basicfm}{plain policy\xspace}
\newcommand{\condfm}{force-conditioned policy\xspace}
\newcommand{\tactilefm}{touch-input policy\xspace}
\newcommand{\snavonly}{slow path only\xspace}
\newcommand{\fastonly}{fast path only\xspace}
\newcommand{\snavonlyshort}{Slow path only\xspace}
\newcommand{\fastonlyshort}{Fast path only\xspace}
\newcommand{\fixedzero}{fixed $\sq=0$\xspace}
\newcommand{\fixedplustwo}{fixed $\sq=+2$\xspace}

\newcommand{\loadcycle}{Load Cycle\xspace}
\newcommand{\steadyload}{Steady Load\xspace}
\newcommand{\blindbox}{Blind Box\xspace}
\newcommand{\fragileload}{Fragile Load\xspace}

\newcommand{\TrainJoints}{22}
\newcommand{\NavFastDelta}{1}
\newcommand{\NavMarginM}{0.25}
\newcommand{\NavMarginRho}{0.2}
\newcommand{\PrimThirteenRatioPctVThree}{63.0}
\newcommand{\RiseTNinetyMedianSOursVThree}{0.98}
\newcommand{\QuantileLawGapMaxAbsNVThree}{0.8}
\newcommand{\ReverseFlowSpearmanTwoVThree}{0.914}
\newcommand{\ReverseFlowSpearmanThreeVThree}{0.900}
\newcommand{\PoseTolBoxMmVThree}{7.7}
\newcommand{\PoseTolBoxDegVThree}{12.7}
\newcommand{\DerLoadRiseAllMedianNOursVThree}{+4.8}
\newcommand{\DerLoadRiseAllMedianNTactileFMVThree}{+1.0}
\newcommand{\DerLoadRiseAllMedianNBasicFMVThree}{+0.6}
\newcommand{\DerSolveFamilyMedianMs}{36.9}
\newcommand{\DerControlStepMs}{20.8}
\newcommand{\DerSolveGpu}{RTX PRO 6000}
\newcommand{\DerBoxNVThree}{4,800}
\newcommand{\DerBoxFourSuccPctOursVThree}{85.7}
\newcommand{\DerBoxFourSuccPctCondFMVThree}{73.0}
\newcommand{\DerBoxFourSuccPctTactileFMVThree}{60.5}
\newcommand{\DerBoxFourSuccPctBasicFMVThree}{57.3}
\newcommand{\DerBoxFourSuccPctSNAVonlyVThree}{79.8}
\newcommand{\DerBoxFourSuccPctFASTonlyVThree}{79.1}
\newcommand{\DerBoxFourSuccPctCondNAVVThree}{38.4}
\newcommand{\DerBoxLeadPpCondFMVThree}{12.7}
\newcommand{\DerBoxLeadPpSNAVonlyVThree}{5.9}
\newcommand{\DerBoxLeadPpFASTonlyVThree}{6.6}
\newcommand{\DerBoxLeadPpCondNAVVThree}{47.2}
\newcommand{\DerBoxDelayTwoHundredSuccPctOursVThree}{82.9}
\newcommand{\DerBoxDelayTwoHundredSuccPctSNAVonlyVThree}{67.0}
\newcommand{\DerBoxDelayTwoHundredSuccPctFASTonlyVThree}{79.6}
\newcommand{\DerBoxDelayTwoHundredSuccPctCondNAVVThree}{36.6}
\newcommand{\DerBoxDelayLeadPpSNAVonlyVThree}{15.9}
\newcommand{\DerSteerHoldNVThree}{5,120}
\newcommand{\DerSteerHoldChangesOursVThree}{1}
\newcommand{\DerSteerHoldChangePctOursVThree}{0.0}
\newcommand{\DerSteerRotGtFifteenPctOursVThree}{7.1}
\newcommand{\DerSteerHoldChangesCondNAVVThree}{1,694}
\newcommand{\DerSteerHoldChangePctCondNAVVThree}{33.1}
\newcommand{\DerSteerRotGtFifteenPctCondNAVVThree}{53.3}
\newcommand{\DerSteerHoldChangePctSNAVonlyVThree}{0.0}
\newcommand{\DerSteerHoldChangePctFASTonlyVThree}{0.0}
\newcommand{\DerBoxDeclaredRefPct}{85.5}
\newcommand{\DerBoxDeclaredOffPct}{85.7}
\newcommand{\DerBoxLeadLoPpCondFMVThree}{8.6}
\newcommand{\DerBoxLeadHiPpCondFMVThree}{16.9}
\newcommand{\DerBoxLeadLoPpCondNAVVThree}{42.3}
\newcommand{\DerBoxLeadHiPpCondNAVVThree}{52.4}
\newcommand{\DerBoxDelayLeadLoPpSNAVonlyVThree}{11.6}
\newcommand{\DerBoxDelayLeadHiPpSNAVonlyVThree}{20.2}
\newcommand{\RealTrials}{20}
\newcommand{\RealCupMediumLoadG}{200}
\newcommand{\RealCupHeavyLoadG}{300}
\newcommand{\RealAllTrials}{80}
\newcommand{\RealPourSuccPctBasicFM}{20}
\newcommand{\RealAllSuccBasicFM}{30}
\newcommand{\RealAllSuccPctBasicFM}{37.5}
\newcommand{\RealPourSuccPctCondFM}{45}
\newcommand{\RealAllSuccCondFM}{41}
\newcommand{\RealAllSuccPctCondFM}{51.3}
\newcommand{\RealPourSuccPctOurs}{80}
\newcommand{\RealAllSuccOurs}{65}
\newcommand{\RealAllSuccPctOurs}{81.3}
\newcommand{\RealCupEmptyLeadPpCondFM}{5}
\newcommand{\RealCupMediumLeadPpCondFM}{30}
\newcommand{\RealCupHeavyLeadPpCondFM}{50}
\newcommand{\RealAllZCondFM}{4.01}

\newcommand{\sq}{s}
\newcommand{\uf}{\mathbf{u}_f}
\newcommand{\xiv}{\boldsymbol{\xi}}
\newcommand{\zv}{\mathbf{z}}
\newcommand{\av}{\mathbf{a}}
\newcommand{\ov}{\mathbf{o}}
\newcommand{\xv}{\mathbf{x}}
\newcommand{\Psiv}{\boldsymbol{\Psi}}
\newcommand{\vv}{\mathbf{v}}

\DeclareMathOperator{\clip}{clip}

\theoremstyle{plain}
\newtheorem{lemma}{Lemma}
\newtheorem{proposition}{Proposition}

\newtheorem*{quantilelaw}{Proposition~\ref*{prop:quantile}}
\newenvironment{assumptions}{\begin{list}{}{\setlength{\leftmargin}{2.2em}\setlength{\labelwidth}{2em}\setlength{\labelsep}{0.2em}\setlength{\itemindent}{0pt}%
  \setlength{\itemsep}{0pt}\setlength{\parsep}{0pt}\setlength{\topsep}{1pt}}}{\end{list}}
\theoremstyle{definition}

\theoremstyle{remark}
\newtheorem{remark}{Remark}
\makeatletter\@addtoreset{paragraph}{section}\makeatother

\renewcommand{\basicfm}{Standard FM\xspace}
\renewcommand{\condfm}{Force-conditioned FM\xspace}
\renewcommand{\tactilefm}{Tactile-input FM\xspace}
\renewcommand{\condnav}{steered Force-conditioned FM\xspace}
\renewcommand{\fixedzero}{\methodname{} (fixed $\sq=0$)\xspace}
\renewcommand{\fixedplustwo}{\methodname{} (fixed $\sq=+2$)\xspace}
\newcommand{\ballpouring}{Steel Ball Pouring\xspace}
\newcommand{\blindcup}{Blind Cup\xspace}
\usepackage{balance}
\makeatletter
\@ifclassloaded{fairmeta}{\newcommand{\balancesharpa}{}}%
                         {\newcommand{\balancesharpa}{\balance}}
\makeatother
\makeatletter\@namedef{ver@fixltx2e.sty}{2016/12/29}\makeatother
\usepackage{dblfloatfix}
\makeatletter
\let\tact@combinedblfloats\@combinedblfloats
\def\@combinedblfloats{\tact@combinedblfloats\setbox\@outputbox\vbox to\textheight{\unvbox\@outputbox}}
\makeatother

\makeatletter\@ifundefined{theHALG@line}{\newcommand{\theHALG@line}{\thealgorithm.\arabic{ALG@line}}}{\renewcommand{\theHALG@line}{\thealgorithm.\arabic{ALG@line}}}\makeatother
\crefname{section}{Sec.}{Secs.}
\Crefname{section}{Section}{Sections}
\crefname{figure}{Fig.}{Figs.}
\Crefname{figure}{Figure}{Figures}
\crefname{table}{Table}{Tables}
\crefname{equation}{Eq.}{Eqs.}

\hypersetup{pdftitle={\papertitle}, pdfauthor={\authornames}, pdfsubject={arXiv preprint},
            pdfkeywords={dexterous manipulation, tactile sensing, flow matching, grasp force}}

\title{\papertitlebreak}

\authorblock
\metadata[Project page]{\expandafter\url\expandafter{\projecturl}}
\renewcommand{\titlelogowidth}{2.8cm}\renewcommand{\titlelogoraise}{-16.7pt}
\newcommand{\lablogoheight}{6mm}\newcommand{\lablogoraise}{-14.124pt}
\AtBeginDocument{\fancyhead[R]{\headerlogo{\raisebox{\lablogoraise}{\includegraphics[height=\lablogoheight]{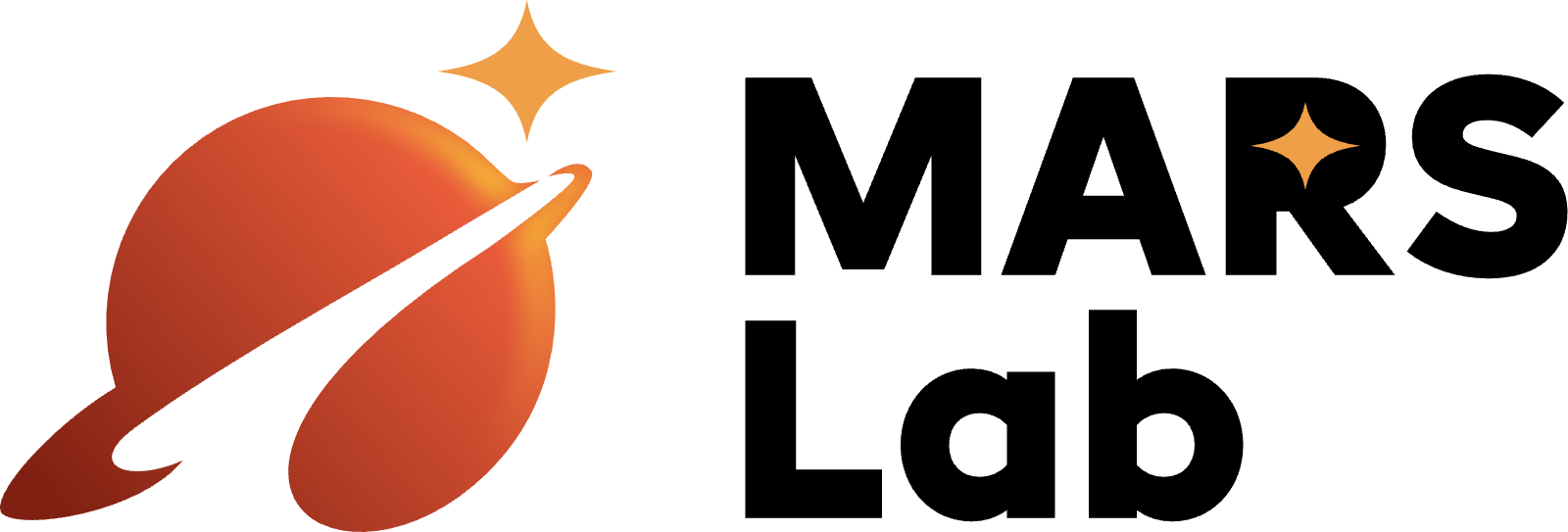}}}}}
\renewcommand{\maketitle}{\twocolumn[\vskip 2mm\relax\mymaketitle\vskip 8mm\relax]}

\abstract{Dexterous hands could let robots handle everyday objects as humans do. Toward this goal, flow-matching policies are increasingly used to imitate dexterous skills from diverse demonstrations. However, when the load, friction, or fragility of an object changes beyond the demonstrations, even policies with tactile input often fail to adapt their grip force, since imitation alone cannot handle such changes. This paper introduces \methodname{}, which adaptively controls the grip force of a flow-matching policy by tuning its initial noise. During training, each demonstration is paired with an initial noise whose component along a fixed force axis increases with its grip force. For an optimally trained policy, we prove that each value of this component commands a fixed quantile of the demonstrated grip forces, so moving the noise along this axis changes how firmly the hand grasps. During execution, \methodname{} moves the noise along this axis toward the grip force that the load requires, in a closed loop with fingertip tactile feedback. With further real-time chunk interpolation, each correction takes effect within the current action chunk, so sudden load changes need not wait for the next policy inference. In simulation, on four tasks with unknown load, friction, and fragility, \methodname{} keeps a stable grasp in \DerBoxFourSuccPctOursVThree\% of episodes, against \DerBoxFourSuccPctBasicFMVThree\% to \DerBoxFourSuccPctCondFMVThree\% for the same architecture trained with prevalent flow matching, tactile input, or a force condition. On a real hand, it succeeds in \RealAllSuccPctOurs\% of \RealAllTrials{} trials across two tasks with unknown loads, against at most \RealAllSuccPctCondFM\% for the baselines.}

\begin{document}

\maketitle

\section{Introduction}
\label{sec:intro}

\looseness=-1
Robot learning from demonstrations has made rapid progress~\citep{jia2026ode}. With diffusion~\citep{chi2023diffusion} and flow-matching policies~\citep{lipman2023flow,black2025pi0}, dexterous hands are beginning to hold and use everyday objects. Holding an object stably, however, depends not only on where the fingers contact the object~\citep{li2026affordance,li2026compassad} but also on how firmly they press~\citep{chen2025dexforce}. A reliable dexterous policy should adapt its grip force to each object and react to such changes in real time. Accordingly, a growing line of work brings tactile sensing into robot policies~\citep{li2022see,guzey2023dexterity,helmut2026farm,shan2026survey}.

Most of these works learn touch by imitation. Demonstrations are recorded with tactile or force sensing~\citep{liu2025forcemimic,adeniji2025feel}. The policy takes these signals as inputs~\citep{li2022see,guzey2023dexterity,yu2025forcevla}, or predicts force or compliance targets for a low-level controller~\citep{helmut2026farm,hou2025adaptive,liu2025forcemimic,adeniji2025feel}. Imitating touch, however, is fragile. Even a small imitation error in grip can let the object slip or crush a fragile one. This matters most when the load changes unexpectedly during a hold, as when a cup is filled, where the grip has to react rather than replay. Yet current demonstrations can hardly cover all such changes. Moreover, touch as an input is easily ignored next to vision and proprioception~\citep{liu2025factr}.

Two lines of work go beyond plain imitation. The first makes force an explicit command. The policy is conditioned on a desired force~\citep{zhao2026closing}, which a controller can then set actively. However, when learned from demonstrations with several grasp modes, the force command also carries the grasp mode of the multimodal policy~\citep{chi2023diffusion,jia2026mars}. As our experiments show, changing it during a hold can therefore change the grasp unpredictably and shift the object in the hand. The second steers a trained policy at inference time. It searches the noise for useful directions~\citep{wagenmaker2025dsrl,tang2026frs} or guides the samples with tactile scores~\citep{zhang2026touchguide}. However, such noise directions are found only after training and need a task reward or reference actions. Tactile guidance also needs an extra model per task.

Humans feel a slip and squeeze harder in response within a fraction of a second~\citep{johansson1984roles,westling1984factors}. Classical controllers reproduce this loop, but only on hand-designed grasps~\citep{tremblay1993estimating,romano2011human}. A learned hand policy needs the same adaptive loop, and thus a control input that adjusts how firmly it holds in real time without changing the grasping pose. The initial noise of flow matching~\citep{lipman2023flow} offers room for such an input. Prior work exploits it to straighten flow paths~\citep{tong2024improving} and to start the flow from the previous action~\citep{jia2026a2a}. Our central hypothesis is that this noise can serve as such a control input. Once one of its directions is tied to the grip force during training, touch can steer it in closed loop, changing how firmly the hand holds.

To this end, we introduce \textbf{T}actile \textbf{A}daptive \textbf{C}ontrol by \textbf{T}uning noise for dexterous hands, abbreviated as \textbf{\methodname{}} (\cref{fig:method}). During training, we order the demonstrations by grip force along one fixed direction of the noise, termed \textit{force-indexed noise}, with the network unchanged. Moving along this direction then makes the hand hold more or less firmly. During execution, \textit{tactile noise tuning} estimates from fingertip touch the grip force that the current load requires. At every control step, the error between the required and the measured grip force moves the noise along this direction, so the grip adapts as the load changes. The reaction thus comes from touch rather than from the demonstrations. A sudden change of load, however, cannot wait for the policy to replan with the updated noise. We further develop \textit{real-time chunk interpolation} to apply each correction promptly within the current action chunk.

We test three hypotheses in simulation and on a real dexterous hand. In simulation, four tasks require holding unseen objects whose load, friction, or fragility is unknown, and the demonstrations never react to touch. \textbf{(H1)}~Steering the force coordinate from touch holds such objects more reliably than every baseline. \methodname{} keeps a stable grasp in \DerBoxFourSuccPctOursVThree\% of the episodes, compared with \DerBoxFourSuccPctBasicFMVThree\% to \DerBoxFourSuccPctCondFMVThree\% for the same network trained with standard flow matching~\citep{lipman2023flow}, tactile input~\citep{li2022see,guzey2023dexterity}, or a force condition~\citep{zhao2026closing}. \textbf{(H2)}~The force coordinate changes how firmly the hand holds but not how it grasps. It sets the grip force within \QuantileLawGapMaxAbsNVThree\,N of the theoretical prediction, and steering it changes the fingers in contact in only \DerSteerHoldChangesOursVThree{} of \DerSteerHoldNVThree{} holds, against \DerSteerHoldChangesCondNAVVThree{} when a force condition is steered instead. \textbf{(H3)}~The grip follows load changes even when each policy inference is delayed. With every inference delayed by 200\,ms, \methodname{} still succeeds in \DerBoxDelayTwoHundredSuccPctOursVThree\% of the episodes, whereas the rate falls to \DerBoxDelayTwoHundredSuccPctSNAVonlyVThree\% without real-time chunk interpolation. On the real hand, a held cup is filled with steel balls, and cups with unknown loads are moved onto a plate. \methodname{} succeeds in \RealAllSuccPctOurs\% of \RealAllTrials{} trials, against \RealAllSuccPctCondFM\% with a force condition and \RealAllSuccPctBasicFM\% with standard flow matching, and its lead grows with the load.

\section{Related Work}
\label{sec:related}

\textbf{Noise in generative policies.}
\looseness=-1
Diffusion and flow-matching policies model multimodal actions~\citep{chi2023diffusion,lipman2023flow,jia2026mars,black2025pi0,kashyap2026cola}. Yet their \textit{Gaussian} noise carries no meaning that a controller could use. Flow matching leaves the source and the pairing of noise and data free. Prior work changes the source~\citep{jia2026a2a,an2026tops}, or uses the pairing for straighter paths~\citep{tong2024improving,pooladian2023multisample,kim2026qcfm}, less mixing of noise and data~\citep{li2024immiscible,zhang2026immiscible} and few-step sampling~\citep{sochopoulos2025conditional}. \methodname{} instead orders the demonstrations of each grasp mode by grip force along one fixed \mbox{direction} of the noise, the optimal-transport coupling on that line~\citep{carlier2010knothe,baptista2024conditional}.

\textbf{Steering trained generative policies.}
Trained diffusion or flow policies can be steered without \mbox{retraining}, through their initial noise~\citep{wagenmaker2025dsrl,tang2026frs,murray2026flowdagger,ni2026pss,song2026pears} or by guiding their samples~\citep{zhang2026touchguide,liu2026dptg,wu2026vital,du2025dynaguide,an2026feedback,wang2025itps,nakamoto2024vgps}. These methods find useful noise or samples after the fact, and the tactile ones need an extra model per task. \methodname{} instead fixes the meaning of one noise direction during training, so a simple controller can move it explicitly.

\textbf{Grip-force control policies.}
\looseness=-1
Classical controllers regulate the grip force with slip detection and friction estimation~\citep{tremblay1993estimating,melchiorri2000slip,romano2011human,veiga2015stabilizing,dong2019maintaining}, but on a hand-designed grasp. Learned policies instead bring force into the policy itself~\citep{shan2026survey}. They take force or touch as inputs~\citep{li2022see,guzey2023dexterity,liu2025factr,yu2025forcevla,li2026forcevla2,lyu2026adapt}, predict force targets for a low-level controller~\citep{helmut2026farm,hou2025adaptive,liu2025forcemimic,adeniji2025feel}, or track a commanded grip force~\citep{zhao2026closing}. Learned from demonstrations, they rarely react to touch beyond what the data show. \methodname{} brings a closed loop into a generative policy. The reaction to touch need not be demonstrated, and the network keeps its architecture and inputs.

\section{Problem Formulation}
\label{sec:prelim}

We build on a conditional flow-matching policy~\citep{lipman2023flow}. Given an observation $\ov\in\mathbb{R}^{d_o}$, $d_o\in\mathbb{N}$, it generates a chunk $\av\in\mathbb{R}^{d}$ of $H\in\mathbb{N}$ joint targets for a hand with $D_a\in\mathbb{N}$ joints, $d=D_aH$. A flow map $\Psiv_\theta(\zv;\ov)$ transports an initial noise $\zv\in\mathbb{R}^d$ to $\av$ by integrating a velocity field $\vv_\theta(\xv,t;\ov)\in\mathbb{R}^d$ with parameters $\theta$ over time $t\in[0,1]$, where $\xv\in\mathbb{R}^d$ is the intermediate sample. Training pairs $\zv\sim\mathcal{N}(\mathbf{0},\mathbb{I}_d)$ with demonstrated chunks $\av\sim p(\av\mid\ov)$ through a coupling $\pi(\zv,\av\mid\ov)$ and minimizes
\begin{equation}
\mathcal{L}(\theta)=\mathbb{E}_{\ov,t,\,(\zv,\av)\sim\pi}\big\|\vv_\theta\big((1-t)\zv+t\av,\,t;\ov\big)-(\av-\zv)\big\|^2
\label{eq:fm}
\end{equation}
with $t\sim\mathcal{U}[0,1]$. For any coupling, the marginal flow $\Psiv$ of the minimizing velocity field transports $\mathcal{N}(\mathbf{0},\mathbb{I}_d)$ to $p(\av\mid\ov)$~\citep{lipman2023flow,tong2024improving}. Which noise is paired with which demonstration is therefore free, and we use this freedom for force control.

Each demonstration $i\in\mathbb{N}$ contains $(\ov_i,\av_i,I_i,m_i,\bar\ov_i)$, with a force label $I_i\in\mathbb{R}_{\ge0}$, the mean summed fingertip normal force over the hold, a grasp mode $m_i\in\mathcal{M}$ from a finite set $\mathcal{M}$, such as which fingers make contact, and a context $\bar\ov_i\in\mathbb{R}^{\bar d}$, $\bar d\in\mathbb{N}$, such as the object size. The demonstrations vary in grip force but never react to unexpected changes. We aim to adaptively control the grip force of the trained policy from tactile feedback, without changing its architecture or inputs.

\begin{figure*}[t]
\centering
\includegraphics[width=\linewidth]{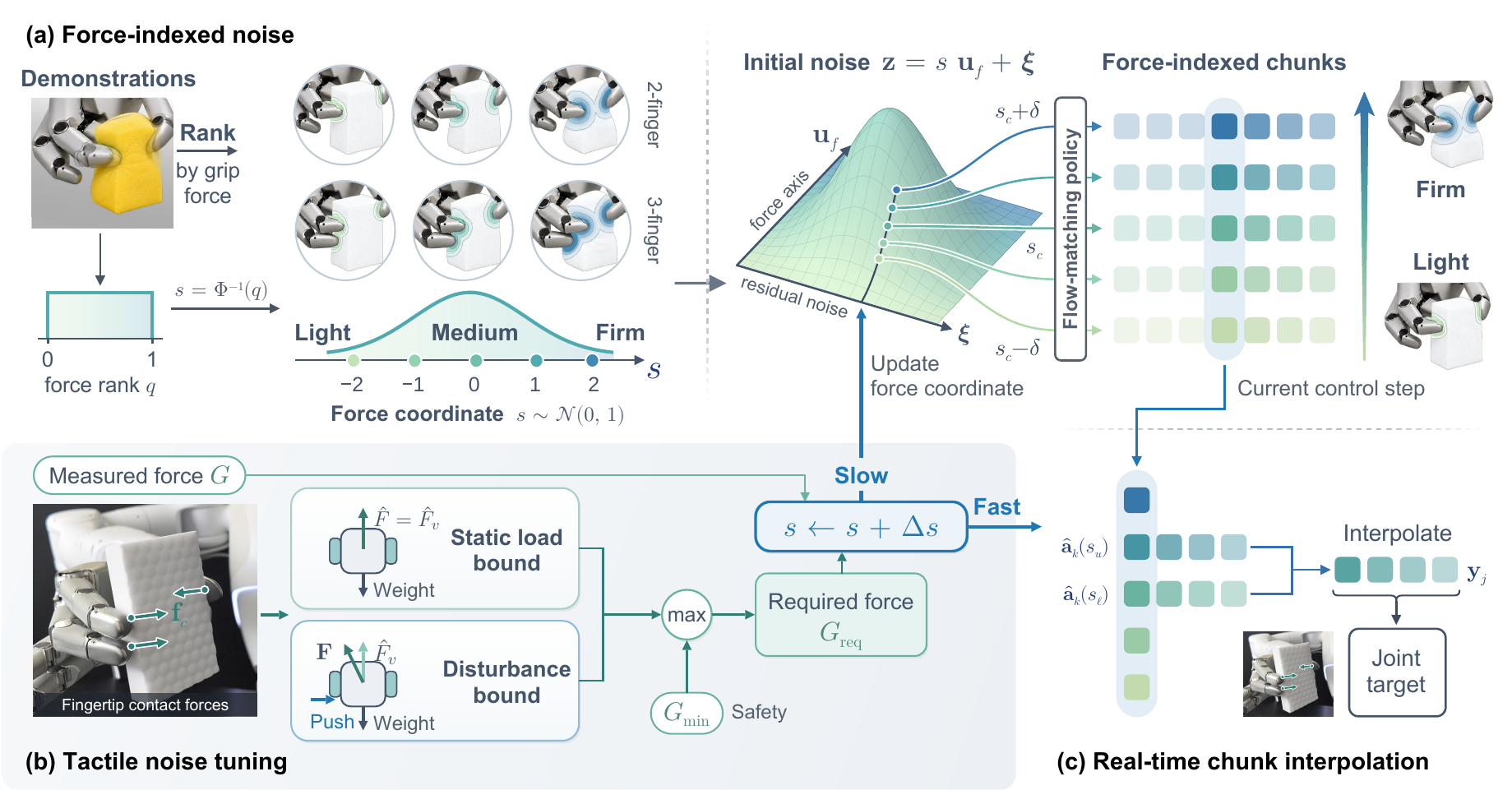}\par
\caption{\textbf{Overview of \methodname{}.} \textbf{(a)}~Force-indexed noise. The demonstrations of each grasp mode are ranked by grip force, and the normal score of the rank becomes the force coordinate $\sq$ of the initial noise $\zv=\sq\uf+\xiv$, with force axis $\uf$ and residual noise $\xiv$. \textbf{(b)}~Tactile noise tuning. The fingertip contact forces $\mathbf{f}_c$ give the required grip force $G_{\mathrm{req}}$, and $\sq$ is steered so that the measured grip force $G$ tracks it. The latest $\sq$ sets the center $\sq_c$ of the next policy inference (slow) and the interpolation at every control step (fast). \textbf{(c)}~Real-time chunk interpolation. Each policy inference starts from five values within $\delta$ of $\sq_c$ and returns five action chunks. At every control step, the joint target $\mathbf{y}_j$ is interpolated between the chunks at $\sq_\ell$ and $\sq_u$, just below and above $\sq$.}
\label{fig:method}
\end{figure*}

\section{Method}
\label{sec:method}

\methodname{} has three parts (\cref{fig:method}).
During training, \emph{force-indexed noise} disentangles grip force into a single component of the noise, allowing the flow to generate actions with controllable grip force (\cref{sec:coupling}).
\emph{Tactile noise tuning} then steers the generation in closed loop according to fingertip tactile feedback (\cref{sec:snav}). To achieve high responsiveness, \emph{real-time chunk interpolation} adjusts actions at the control rate, keeping the grasp resilient to external disturbances or time-varying object properties (\cref{sec:fast}). The whole procedure of \methodname{} is listed in \cref{alg:main}. Proofs are given in Appendix~\ref{app:theory} and implementation details in Appendix~\ref{app:details}.

\subsection{Force-Indexed Noise}
\label{sec:coupling}
To make the grip force of the generated actions controllable, force-indexed noise uses one direction of the initial noise as a control input, with the network unchanged.

\textbf{Noise decomposition.}
We fix a unit vector $\uf\in\mathbb{R}^d$, drawn once at random, and call it the \emph{force axis}. Every initial noise splits into its component along this axis and a residual orthogonal to it,
\begin{equation*}
\zv=\sq\,\uf+\xiv,\qquad \sq\in\mathbb{R},\quad \xiv\in\mathbb{R}^d,\quad \uf^\top\xiv=0,
\end{equation*}
where we define $\sq$ as the \emph{force coordinate} and $\xiv$ as the \emph{residual noise}. The force coordinate is a part of the noise, not a network input. We want $\sq$ to set the grip force of the generated chunk, and leave everything else, such as which fingers grasp, to $\xiv$.

\textbf{Coupling constraints.}
The physical meaning of $\sq$ is not inherent to the force axis but determined by how the coupling assigns $\sq$ to the demonstrations. To keep the structure of flow matching, however, the coupling must leave the initial noise standard normal given the observation (\cref{sec:prelim}). Since $\uf$ is a unit vector, this requirement is met when $\sq\sim\mathcal{N}(0,1)$ and $\xiv\sim\mathcal{N}(\mathbf{0},\mathbb{I}_d-\uf\uf^\top)$ are independent of each other and of the observation. Therefore, the values of $\sq$ given to the demonstrations must satisfy two requirements. (i) \emph{Monotonicity} requires the values to increase with the grip force, so that $\sq$ orders the grip. (ii) \emph{Conditional normality} requires the values to be standard normal within every context and grasp mode.

\textbf{Force rank pairing.}
The normal score of the force rank meets both requirements. Let $\mathcal{F}_{I\mid\bar\ov,m}$ denote the distribution function of the force label $I$ with context $\bar\ov$ and mode $m$. To obtain a quantity that increases with the grip force, we rank demonstration $i$ by its force label and normalize the rank to $(0,1)$, which gives its quantile level $q_i=\mathcal{F}_{I\mid\bar\ov_i,m_i}(I_i)\in(0,1)$. By the probability integral transform, $q_i$ is uniformly distributed within every context and mode. With $\Phi$ the standard normal distribution function, its normal score $\Phi^{-1}(q_i)$ therefore increases with $I_i$ and is standard normal within every context and mode.

Accordingly, force-indexed noise pairs demonstration $i$ with the initial noise $\zv_i=\sq_i\,\uf+\xiv_i$, where
\begin{equation*}
\sq_i=\Phi^{-1}(q_i),\qquad \xiv_i\sim\mathcal{N}\big(\mathbf{0},\,\mathbb{I}_d-\uf\uf^\top\big).
\end{equation*}
This assignment is the only one that meets both requirements, by the conditional \textit{Rosenblatt} transformation~\citep{rosenblatt1952remarks} (\cref{prop:unique} in Appendix~\ref{app:theory}).

\textbf{Quantile law.}
During training, the coupling derives the force coordinate from the grip force of each demonstration. At execution, the controller instead sets $\sq$ directly. Let $\hat\av(\sq)=\Psiv(\sq\,\uf+\xiv;\ov)$ denote the chunk generated at $\sq$ and $I(\hat\av(\sq))$ its grip force. The following proposition shows that the trained policy maps $\sq$ back to the grip force it encodes.
\begin{proposition}[Quantile law, informal]
\label{prop:quantile}
Suppose that $\sq$ can be read off the interpolated sample $(1-t)\zv+t\av$ and the observation for every $t<1$. Then, for almost every $(\ov,\sq,\xiv)$ under the coupling, the grip force of $\hat\av(\sq)$ is the $\Phi(\sq)$-quantile of the grip forces demonstrated with the same context and the same grasp mode,
\begin{equation}
I(\hat\av(\sq))=\mathcal{F}^{-1}_{I\mid\bar\ov,m}\big(\Phi(\sq)\big),
\label{eq:quantile}
\end{equation}
where $m$ is the grasp mode of $\hat\av(\sq)$.
\end{proposition}
Its proof is given in Appendix~\ref{app:theory}. The coordinate thus reads in quantiles rather than newtons. This brings two practical benefits. First, a value of $\sq$ means the same relative grip force on every object, so one slope per grasp mode serves all objects. Second, the slope $\mathrm{d}I/\mathrm{d}\sq$ is positive within a grasp mode, so feedback on $\sq$ never meets a reversed slope. The condition of \cref{prop:quantile} holds when $\uf$ is orthogonal to the variation of the demonstrated chunks given the observation. For our random $\uf$ it holds only approximately. \Cref{eq:quantile} is therefore an idealized limit, and \cref{sec:res_dial} measures how closely the trained policy follows it.

\begin{figure}[!t]
\begin{algorithm}[H]
\caption{\textbf{\methodname.} Training and execution.}
\label{alg:main}
\begin{algorithmic}[1]
\Statex \textbf{Training.} Input $\{(\ov_i,\av_i,I_i,m_i,\bar\ov_i)\}_i$, $\uf$
\State \algshade{$\sq_i\gets\Phi^{-1}(q_i)$ for all $i$}
\Repeat
  \State sample a minibatch of $i$, $t\sim\mathcal{U}[0,1]$
  \State \algshade{$\xiv_i\sim\mathcal{N}(\mathbf{0},\mathbb{I}_d-\uf\uf^\top)$, $\zv_i\gets\sq_i\uf+\xiv_i$}
  \State gradient step on \cref{eq:fm}
\Until{converged}
\vspace{9pt}
\Statex \textbf{Execution.} Input $\vv_\theta$, $\uf$, output target $\mathbf{y}_j$
\State sample $\xiv$, initialize $\sq$
\For{every control step $j$}
  \State update $\sq$ by \cref{eq:greq,eq:snav}
  \If{tactile event \textbf{or} $P$ steps elapsed}
    \State $\sq_c\gets\sq$, $j_c\gets j$
    \State infer chunks at $\sq_c+\delta\{-1,-\tfrac12,0,\tfrac12,1\}$
  \EndIf
  \State $\lambda\gets(\sq-\sq_\ell)/(\sq_u-\sq_\ell)$, $k\gets j-j_c$
  \State $\mathbf{y}_j\gets(1-\lambda)\,\hat\av_k(\sq_\ell)+\lambda\,\hat\av_k(\sq_u)$
\EndFor
\end{algorithmic}
\end{algorithm}
\vspace{-10pt}
{\footnotesize\raggedright\noindent\hspace*{0.6em}{\setlength{\fboxsep}{0pt}\setlength{\fboxrule}{0.4pt}\fcolorbox{dialblue}{dialtint}{\rule{0pt}{1ex}\rule{1ex}{0pt}}}~Shaded lines are the only training change from standard flow matching.\par}
\end{figure}

\subsection{Tactile Noise Tuning}
\label{sec:snav}
To adjust the grip force from tactile feedback, tactile noise tuning closes the loop on the force coordinate. Since the grip force increases with $\sq$ (\cref{sec:coupling}), classical grip-force controllers~\citep{westling1984factors,johansson1984roles,tremblay1993estimating,romano2011human} can also be applied to $\sq$ directly.

\textbf{Grip force modeling.}
We first model the required grip force and estimate it from the tactile feedback. For each pad $c$ in contact, let $\mathbf{f}_c\in\mathbb{R}^3$ denote its contact force and $\mathbf{n}_c\in\mathbb{R}^3$ its unit normal. The grip force $G=\sum_c\mathbf{n}_c^\top\mathbf{f}_c\in\mathbb{R}_{\ge0}$ is the total normal force, and the resultant contact force $\mathbf{F}=\sum_c\mathbf{f}_c\in\mathbb{R}^3$, which excludes the internal forces between opposing fingers, balances the external load.
The vertical load $\hat F_v\in\mathbb{R}_{\ge0}$ is the vertical component of $\mathbf{F}$, which comprises the weight and any load added along gravity, and the total load $\hat F\in\mathbb{R}_{\ge0}$ is the magnitude of $\mathbf{F}$. The friction estimate $\hat\mu\in(0,1]$ starts at a conservative prior and drops only when the object slips.

As friction supports at most $\hat\mu G$, the required grip force is the maximum of three bounds,
\begin{equation}
G_{\mathrm{req}}=\max\big(\underbrace{G_{\min}}_{\text{safety}},\ \underbrace{(1+\gamma)\,\hat F_v/\hat\mu}_{\text{static load}},\ \underbrace{(1+\gamma_d)\,\hat F/\hat\mu}_{\text{disturbance}}\big),
\label{eq:greq}
\end{equation}
with safety margins $\gamma=\NavMarginM$ and $\gamma_d=\NavMarginRho$~\citep{westling1984factors}. The safety bound $G_{\min}>0$ keeps the pads in contact for each grasp mode. The static load bound $G_v=(1+\gamma)\,\hat F_v/\hat\mu$ dominates while the object is held still, since $\hat F=\hat F_v$ and $\gamma>\gamma_d$, and the disturbance bound takes over when a sideways disturbance, such as a side push, makes $\hat F > \hat F_v$.

\textbf{Force coordinate steering.}
At every control step $j\in\mathbb{N}$ of duration $\Delta t>0$, the coordinate is steered so that $G$ tracks $G_{\mathrm{req}}$,
\begin{equation}
\begin{aligned}
\sq_{j+1}&=\clip\big(\sq_j+\Delta\sq_j,\ \sq_{\min},\ \sq_{\max}\big),\\
\Delta\sq_j&=\frac{1}{\hat k_G}\big(k_p\Delta t\,[G_{\mathrm{req}}-G]_+ +\Delta G_{v,j}\big),
\end{aligned}
\label{eq:snav}
\end{equation}
where $\Delta\sq_j\in\mathbb{R}$ is the step of the coordinate, $\hat k_G=\mathrm{d}G/\mathrm{d}\sq>0$ converts grip force into coordinate, $[\,\cdot\,]_+=\max(\cdot,0)$, $k_p>0$ is a gain, $\sq_{\min},\sq_{\max}\in\mathbb{R}$ bound the coordinate to the range that the demonstrations cover, and $\Delta G_{v,j}$ is the change of $G_v$ since its last response. The first term is a feedback, a damped \textit{Newton} step on the grip deficit, and the second is a feed-forward that responds to a load change without waiting for a deficit. The slope $\hat k_G$ is measured per grasp mode and refined online. The feedback only raises $\sq$, and a separate relaxation rule slowly lowers it when the grip force exceeds $G_{\mathrm{req}}$ by a margin without slip (Appendix~\ref{app:details}).

\subsection{Real-Time Chunk Interpolation}
\label{sec:fast}
Adjusting the grip force from tactile feedback requires a high update rate, but each policy inference takes longer than a control step. Since one inference can cover a range of grip forces, real-time chunk interpolation generates candidate action chunks at several values of $\sq$ in each inference, and interpolates among them at the latest $\sq$ between inferences.

\begin{figure*}[!t]
\centering
\begin{minipage}[t]{\columnwidth}
\centering
\includegraphics[width=\linewidth]{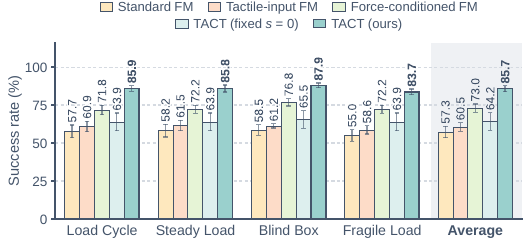}
\par
\caption{\textbf{Success rates in simulation.} Five random seeds and \DerBoxNVThree{} episodes per method. Whiskers show the standard deviation over the seeds.}
\label{fig:success}
\end{minipage}\hfill
\begin{minipage}[t]{\columnwidth}
\centering
\includegraphics[width=\linewidth]{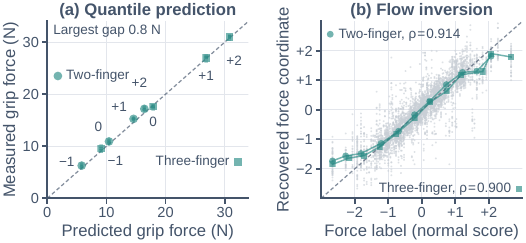}
\par
\caption{\textbf{Validation of the quantile law.} \textbf{(a)}~Measured \textit{vs.} predicted grip force at four fixed values of $\sq$ (numbers at the marks). \textbf{(b)}~Force coordinate recovered from held-out demonstrations \textit{vs.} their force labels.}
\label{fig:dial}
\end{minipage}
\end{figure*}

\textbf{Force-indexed chunks.}
Inferences are event-triggered by a change of load, slip or over-pressure at the pads, and occur at least once every $P\in\mathbb{N}$ control steps. Each inference runs in one batch at five values $\sq_c+\delta\{-1,-\tfrac12,0,\tfrac12,1\}$ around the current force coordinate $\sq_c$, where $\delta=\NavFastDelta$ spans one standard deviation of $\sq$.
The inference runs alongside the control loop and returns five $H$-step candidate action chunks that share one residual noise and differ in grip force.

\textbf{Control-rate interpolation.}
Let $\sq_\ell\in\mathbb{R}$ and $\sq_u\in\mathbb{R}$ denote the adjacent force coordinates of the candidate chunks just below and above the latest $\sq$. At every control step $j$, the target is interpolated linearly between the two chunks at $\sq_\ell$ and $\sq_u$. Within the two chunks, the row is chosen by the number of control steps since the inference started, which keeps them aligned with time. A change of tactile feedback thus reaches the sent target without waiting for the next inference, with an error bounded by the spacing of the force coordinates (\cref{prop:interp} in Appendix~\ref{app:theory}).

\section{Experiments}
\label{sec:results}

In this part, we test the three hypotheses of \cref{sec:intro} on adaptation (\textbf{H1}), controllability (\textbf{H2}), and real-time response (\textbf{H3}), one per component of \methodname.

\subsection{Experimental Setup}
\label{sec:setup}

\textbf{Tasks.}
In simulation, a hand with \TrainJoints{} degrees of freedom and five fingertip tactile pads holds a box in Isaac Lab~\citep{mittal2025isaaclab}. Four tasks each hide a different property from the policy. Two hide a 6\,N load, which is added, removed, and added again in \loadcycle{} and added once in \steadyload. In \blindbox, the box is one of three look-alikes that are heavy, fragile, or slippery. In \fragileload, the box receives the load and breaks above an unknown force. An episode succeeds if the box stays in the hand unbroken and within \PoseTolBoxMmVThree\,mm and \PoseTolBoxDegVThree$^\circ$ of its initial pose. The real hand has \TrainJoints{} degrees of freedom and a six-axis tactile sensor on each fingertip (\cref{fig:real}). In \ballpouring, steel balls are poured into a held cup, so the load rises continuously. In \blindcup, the hand moves a cup with an unknown load (empty, medium at \RealCupMediumLoadG\,g, or heavy at \RealCupHeavyLoadG\,g) onto a plate.

\begin{figure*}[!t]
\centering
\begin{minipage}[t]{\columnwidth}
\centering
\includegraphics[width=\linewidth]{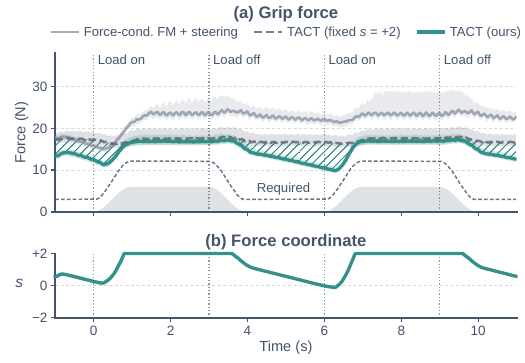}
\par
\caption{\textbf{Load adaptation on \loadcycle.} \textbf{(a)}~Grip force and hidden load (gray). Hatching marks the grip force that \methodname{} saves relative to \fixedplustwo. \textbf{(b)}~Force coordinate of \methodname. Medians and interquartile bands over two-finger holds, three random seeds.}
\label{fig:lur}
\end{minipage}\hfill
\begin{minipage}[t]{\columnwidth}
\centering
\includegraphics[width=\linewidth]{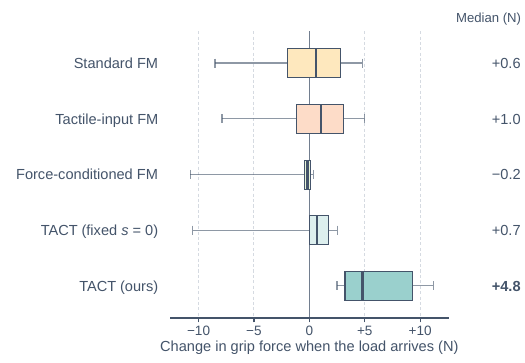}
\par
\caption{\textbf{Grip-force response to the hidden load.} Change in grip force when the 6\,N load of \steadyload{} arrives. Boxes span the 25th to 75th percentiles, whiskers the 10th to 90th, and the lines in the boxes mark the medians. Five random seeds.}
\label{fig:rise}
\end{minipage}
\end{figure*}

\textbf{Baselines.}
In simulation, all methods share the network, the scripted demonstrations, and the executor of \methodname, and none knows the true load, friction, or break threshold. \basicfm{} uses standard flow matching (FM)~\citep{lipman2023flow}. \condfm{} adds a scalar force condition~\citep{zhao2026closing}, fixed at its training mean at test time. \tactilefm{} adds the fingertip readings as input~\citep{li2022see,guzey2023dexterity}. \fixedzero{} runs without tactile noise tuning. The \condnav{} applies our tuning and interpolation to the force condition instead of the force coordinate. On the real robot, we compare with \basicfm{} and \condfm, the strongest baseline in simulation. All three learn from demonstrations on this robot and see no camera image.

\textbf{Evaluation protocol.}
In simulation, every policy is trained with five random seeds and tested on unseen object instances. Differences are given in percentage points (pp) with 95\% confidence intervals (CIs) from a bootstrap over object instances. On the real robot, each method runs \RealTrials{} trials per condition, and a trial succeeds if the cup stays in the hand until the pouring ends or the cup is on the plate. Pooled success rates are compared with a two-proportion $z$-test. Appendix~\ref{app:details} describes the simulated tasks, the training, and the controller.

\subsection{Simulation Results}
\label{sec:res_main}

\textbf{Reliability.}
Over the four tasks, \methodname{} succeeds in \DerBoxFourSuccPctOursVThree\% of the episodes, against \DerBoxFourSuccPctBasicFMVThree\% for \basicfm{} up to \DerBoxFourSuccPctCondFMVThree\% for \condfm{} (\cref{fig:success}). Its lead over \condfm{} is $+\DerBoxLeadPpCondFMVThree$\,pp (95\% CI [\DerBoxLeadLoPpCondFMVThree, \DerBoxLeadHiPpCondFMVThree]) and holds on every task and seed, which confirms \textbf{H1}. \tactilefm{} gains little (\DerBoxFourSuccPctTactileFMVThree\%), likely because the demonstrations never react to touch~\citep{dehaan2019causal,liu2025factr}.

\textbf{Load adaptation.}\label{sec:res_adapt}
\Cref{fig:lur} shows how \methodname{} follows the hidden load on \loadcycle. When the load arrives, the force coordinate rises, and the grip force completes 90\% of its rise after a median of \RiseTNinetyMedianSOursVThree\,s. The grip relaxes after the load is removed and tightens again when the load returns. Over the cycle, its excess over the required grip force is \PrimThirteenRatioPctVThree\% of that of \fixedplustwo, which holds firmly throughout. The \condnav{} also raises its grip force with the load but keeps most of it after the load is removed. The methods without steering barely respond (\cref{fig:rise}). When the 6\,N load of \steadyload{} arrives, the median grip force changes by \DerLoadRiseAllMedianNOursVThree\,N for \methodname, against \DerLoadRiseAllMedianNTactileFMVThree\,N for \tactilefm{} and \DerLoadRiseAllMedianNBasicFMVThree\,N for \basicfm.

\begin{figure*}[!t]
\centering
\includegraphics[width=\textwidth]{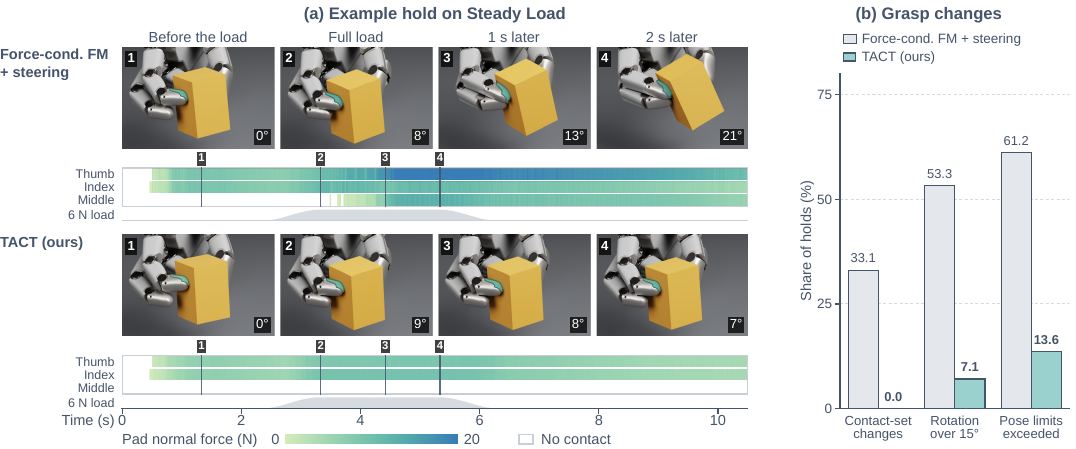}
\par
\caption{\textbf{Grasp preservation.} \textbf{(a)}~Example hold on \steadyload{} with the \condnav{} and with \methodname. Fingertip pads are colored by normal force, and the angles give the rotation of the box since frame~1. \textbf{(b)}~Share of holds in which the fingers in contact change, and share of the holds that keep the box in which it rotates by more than $15^\circ$ (\blindbox{} excluded) or exceeds the pose limits of the success criterion. Five random seeds.}
\label{fig:grasp}
\end{figure*}

\begin{table}[!b]
\caption{\textbf{Ablation study in simulation.}}
\label{tab:ablation}
\centering\footnotesize
\setlength{\tabcolsep}{3.5pt}

\begin{tabular*}{\columnwidth}{@{\extracolsep{\fill}}l ccc@{}}
\toprule
 & \multicolumn{2}{c}{Success (\%) $\uparrow$} & Contact-set \\
\cmidrule(lr){2-3}
Method & Four tasks & $+200$\,ms$^{\dagger}$ & changes (\%) $\downarrow$ \\
\midrule
\begin{tabular}[t]{@{}l@{}}Force-cond.\ FM\\\hspace{0.7em}+ steering\end{tabular} & \DerBoxFourSuccPctCondNAVVThree & \DerBoxDelayTwoHundredSuccPctCondNAVVThree & \DerSteerHoldChangePctCondNAVVThree \\
\snavonlyshort & \DerBoxFourSuccPctSNAVonlyVThree & \DerBoxDelayTwoHundredSuccPctSNAVonlyVThree & \phantom{0}\textbf{\DerSteerHoldChangePctSNAVonlyVThree} \\
\fastonlyshort & \DerBoxFourSuccPctFASTonlyVThree & \DerBoxDelayTwoHundredSuccPctFASTonlyVThree & \phantom{0}\textbf{\DerSteerHoldChangePctFASTonlyVThree} \\
\midrule
\oursshort{} (ours) & \textbf{\DerBoxFourSuccPctOursVThree} & \textbf{\DerBoxDelayTwoHundredSuccPctOursVThree} & \phantom{0}\textbf{\DerSteerHoldChangePctOursVThree} \\
\bottomrule
\end{tabular*}
\par\vspace{2pt}{\scriptsize\raggedright $^{\dagger}$On \loadcycle, with 200\,ms added to every inference.\par}
\end{table}

\textbf{Force controllability.}\label{sec:res_dial}
We hold the force coordinate at $\sq\in\{-1,0,+1,+2\}$ on \steadyload. Before the load arrives, the median grip force is within \QuantileLawGapMaxAbsNVThree\,N of the prediction of \cref{eq:quantile}, which has no fitted parameter (\cref{fig:dial}(a)). Conversely, integrating held-out demonstrations backwards through the trained flow~\citep{tang2026frs} recovers the normal scores of their force labels, with mean \textit{Spearman} correlations of \ReverseFlowSpearmanTwoVThree{} and \ReverseFlowSpearmanThreeVThree{} for the two grasp modes (\cref{fig:dial}(b)). The force coordinate thus sets the grip force as predicted, without calibration (\textbf{H2}).

\newlength{\realfh}\newlength{\realfw}\newlength{\realcw}\newlength{\realrg}
\begin{figure*}[!b]
\centering
\resizebox{\textwidth}{!}{\parbox{490.2pt}{\fontfamily{phv}\selectfont\footnotesize\color{black!55}%
\definecolor{realink}{HTML}{44546A}%
\definecolor{realrule}{HTML}{BCC4CE}%
\setlength{\realcw}{197.1pt}%
\setlength{\realrg}{1pt}%
\setlength{\realfw}{\dimexpr(490.2pt-\realcw-33pt)/4\relax}%
\setlength{\realfh}{0.76653\realfw}%
\newcommand{\realtitle}[1]{{\bfseries\color{realink}\strut#1}}%
\newcommand{\realframe}[2]{\makebox[\realfw][l]{\includegraphics[width=\realfw]{figures/#1}\hspace{-\realfw}\hspace{1.5pt}%
\raisebox{\dimexpr\realfh-1.5pt-\height\relax}{\setlength{\fboxsep}{1pt}\colorbox{black!75}{\scriptsize\color{white}\vphantom{Pg}#2}}}}%
\newcommand{\realcol}[7]{\vbox{\offinterlineskip\hbox to\realfw{\hfil{\scriptsize\color{realink}\strut#1}\hfil}\vskip1.5pt
\hbox{\realframe{#2}{#3}}\vskip\realrg\hbox{\realframe{#4}{#5}}\vskip\realrg\hbox{\realframe{#6}{#7}}}}%
\newcommand{\realtime}{\vbox to\dimexpr3\realfh+2\realrg\relax{\offinterlineskip
\hbox to8pt{\hss\rotatebox{-90}{\footnotesize\bfseries\color{realink}Time}\hss}\vskip3pt
\cleaders\hbox to8pt{\hss{\color{realink}\vrule width1.1pt height0.5pt}\hss}\vfill
\hbox to8pt{\hss\vrule width0pt height6.6pt\pdfliteral{q 0.2667 0.3294 0.4157 rg -0.55 4.8 1.1 1.8 re f 0 0 m -2.8 6.6 l 0 5.1 l 2.8 6.6 l h f Q}\hss}}}%
\newcommand{\realsep}[1]{\hbox to10pt{\hss\vbox to#1{\offinterlineskip\color{realrule}\cleaders\vbox to5.2pt{\hrule width0.5pt height3pt\vfil}\vfill}\hss}}%
\newcommand{\realpanel}[3]{\vbox{\offinterlineskip\hbox to#1{\hss\realtitle{#2}\hss}\vskip1pt\hbox{#3}}}%
\setbox2\hbox{\vbox{\offinterlineskip\hbox to\dimexpr\realfw+8pt\relax{\realtitle{(a) \ballpouring}\hss}\vskip1pt\hbox{\realtime\realcol{\hskip-8pt\hbox to\dimexpr\realfw+8pt\relax{\hss Continuously rising load\hss}}{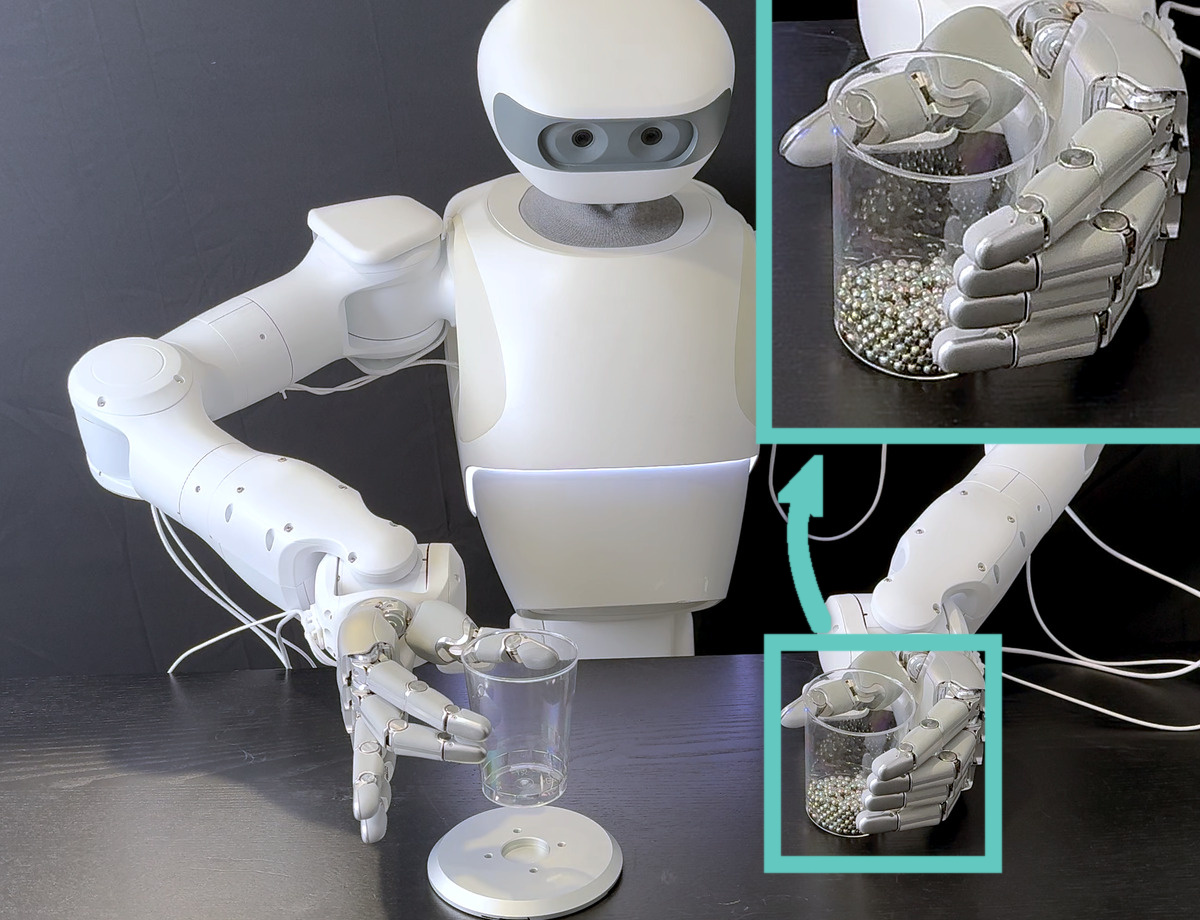}{Empty}%
{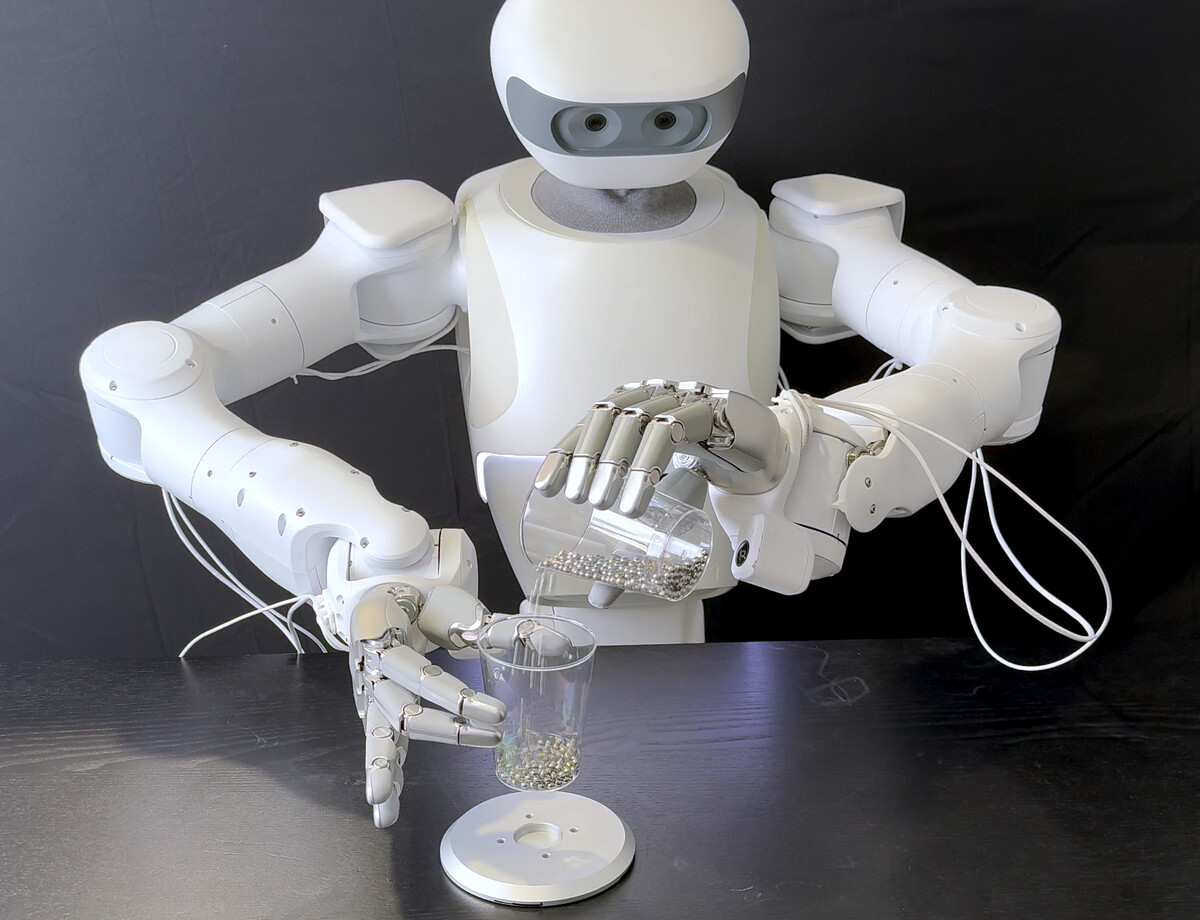}{Pouring}{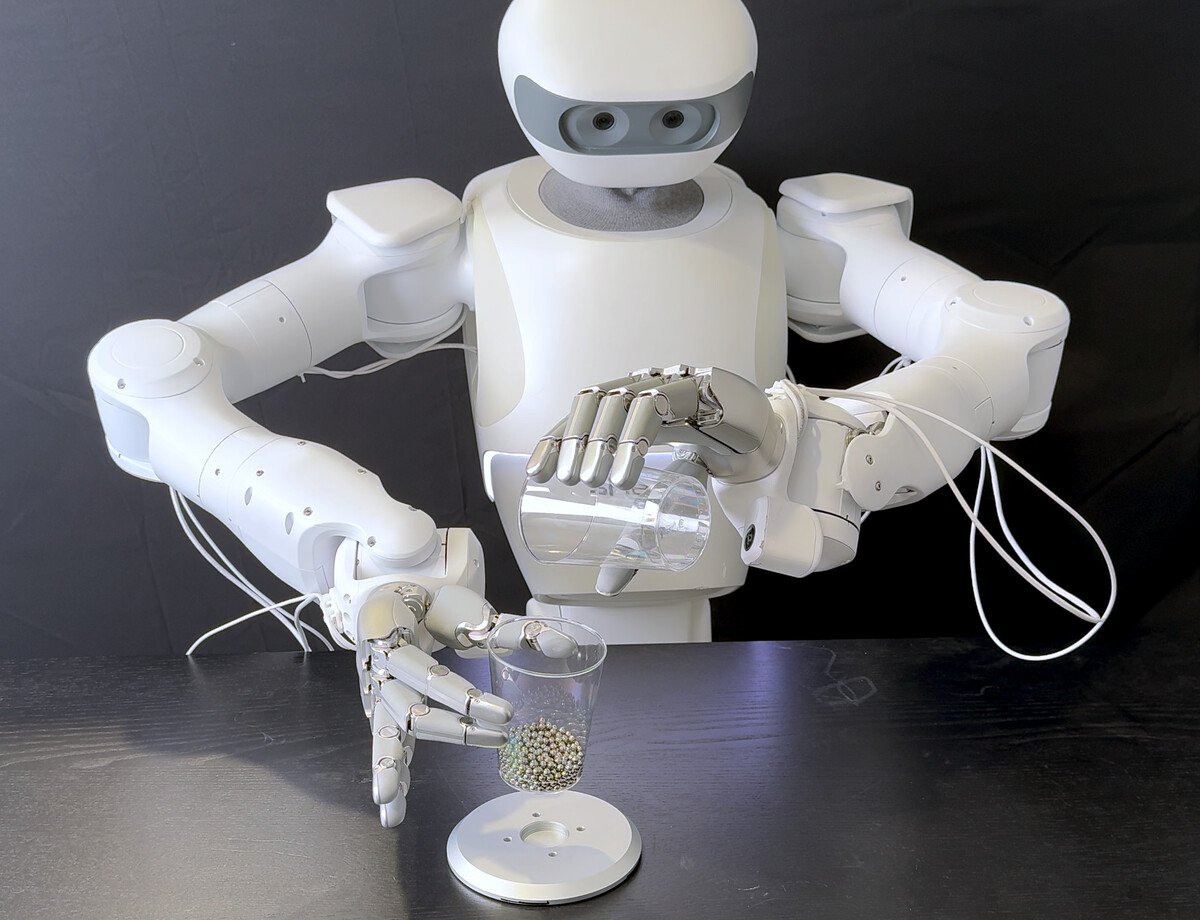}{Filled}}}}%
\noindent\leavevmode\copy2\realsep{\dimexpr\ht2-20.5pt\relax}%
\realpanel{\dimexpr3\realfw+6pt\relax}{(b) \blindcup}{\realcol{Empty}{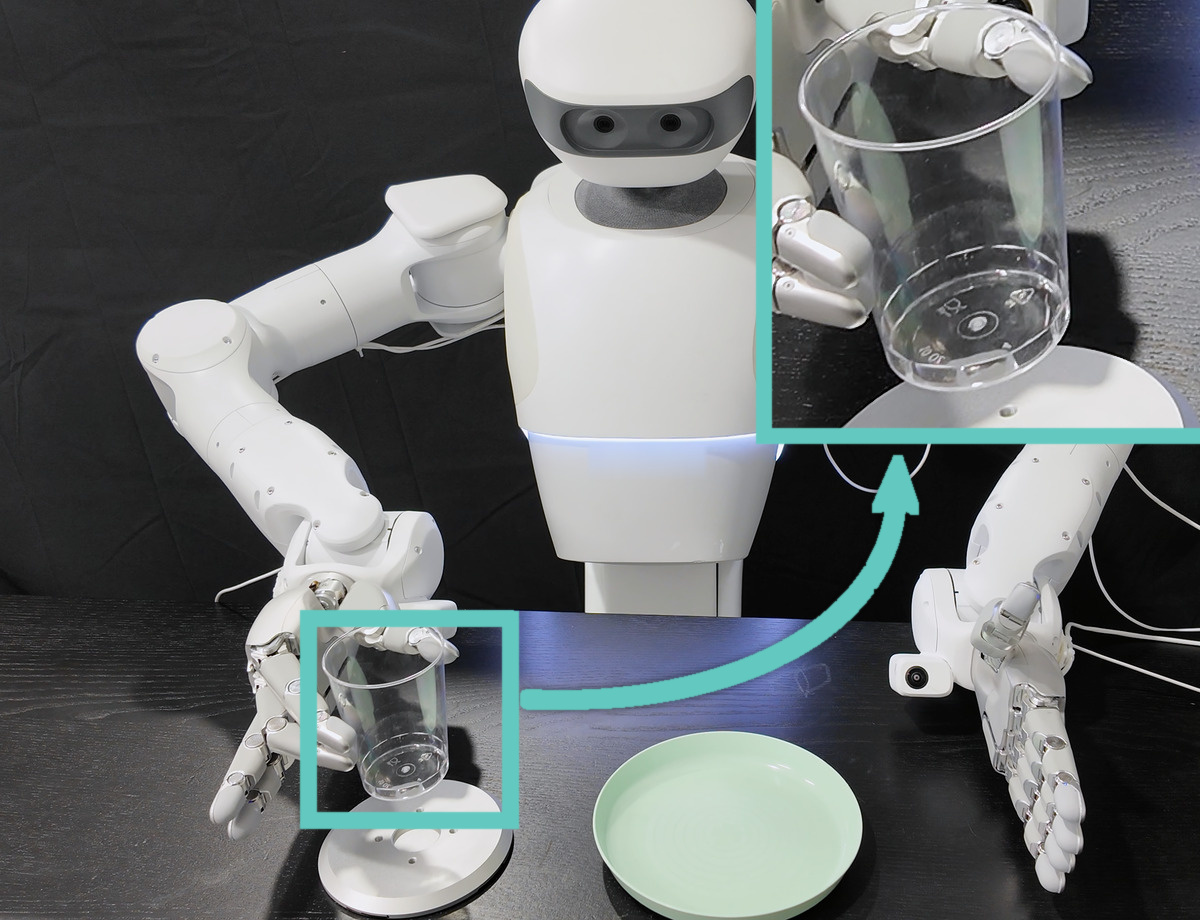}{Grasp}%
{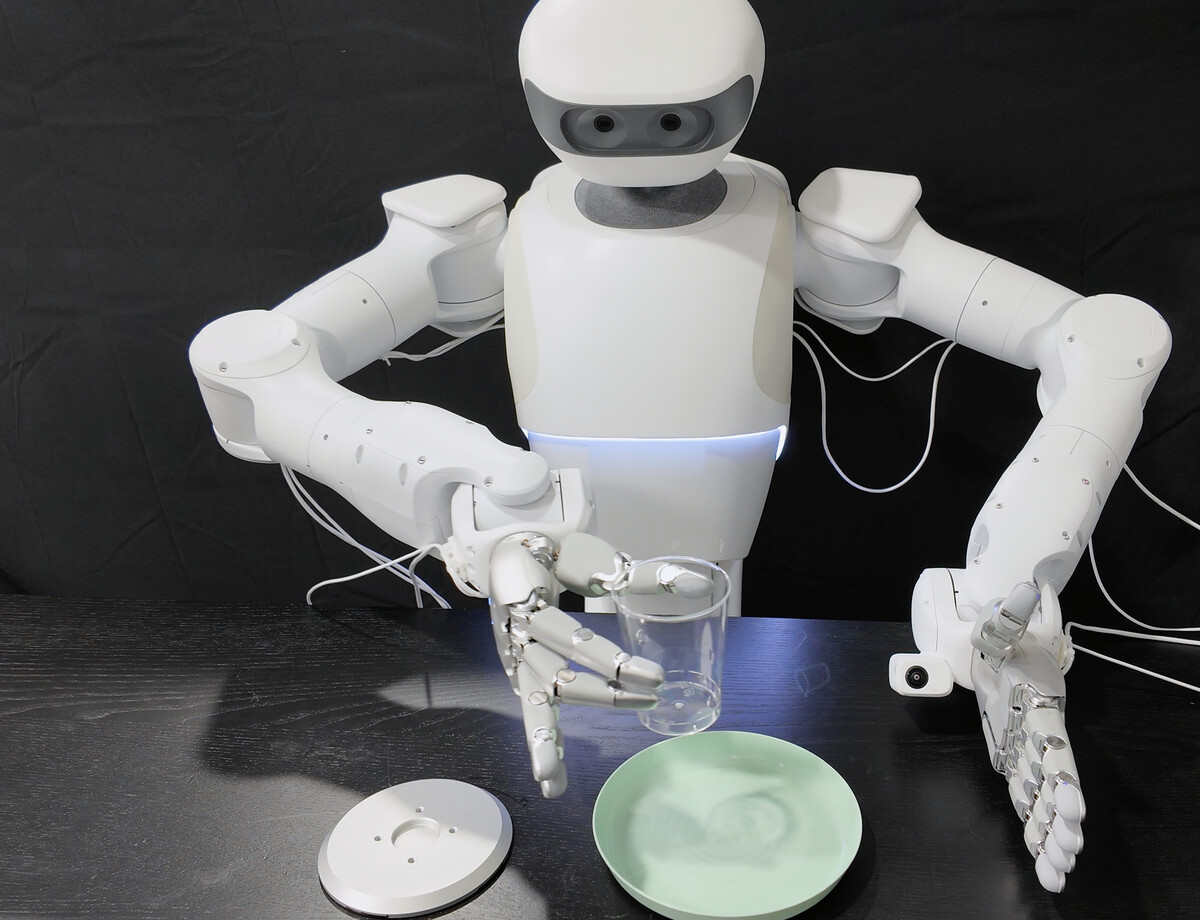}{Carry}{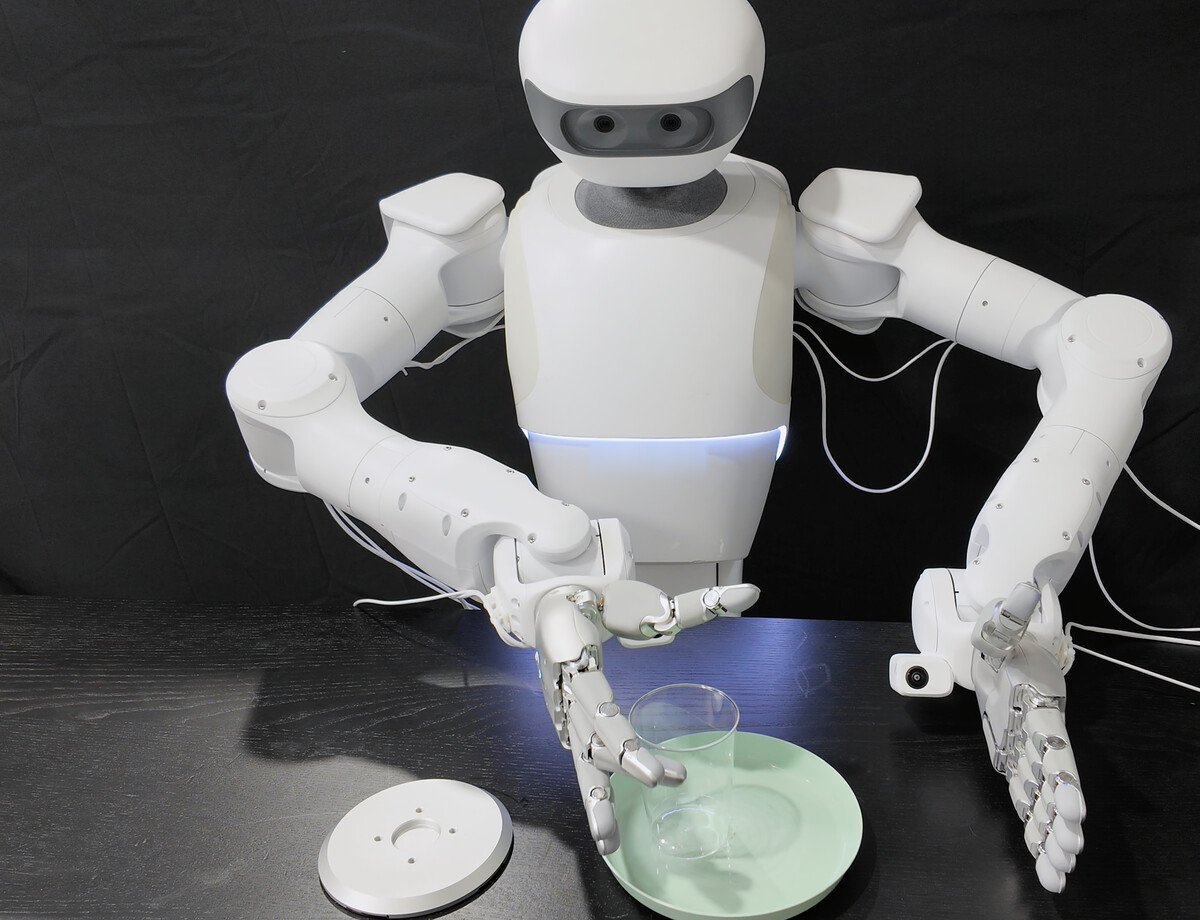}{Release}\hspace{3pt}%
\realcol{Medium load}{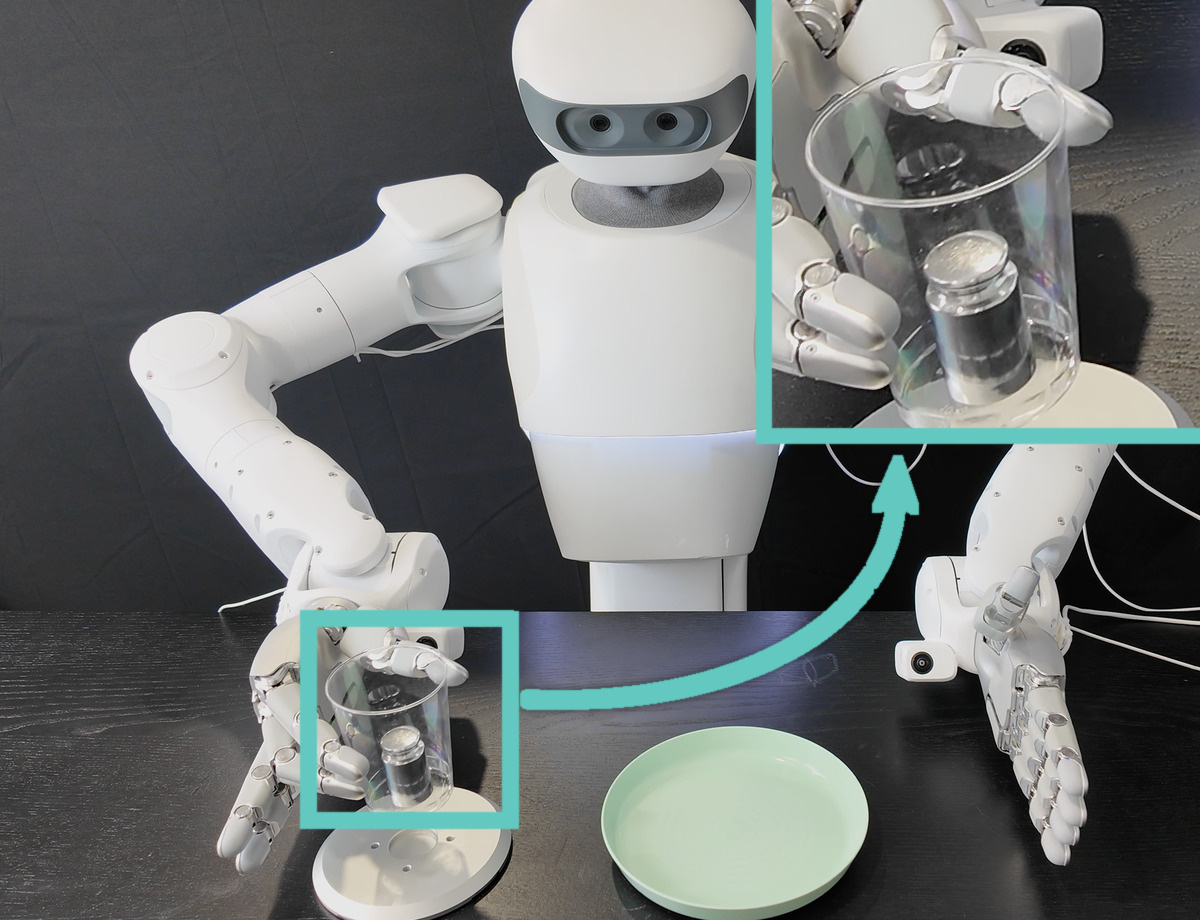}{Grasp}%
{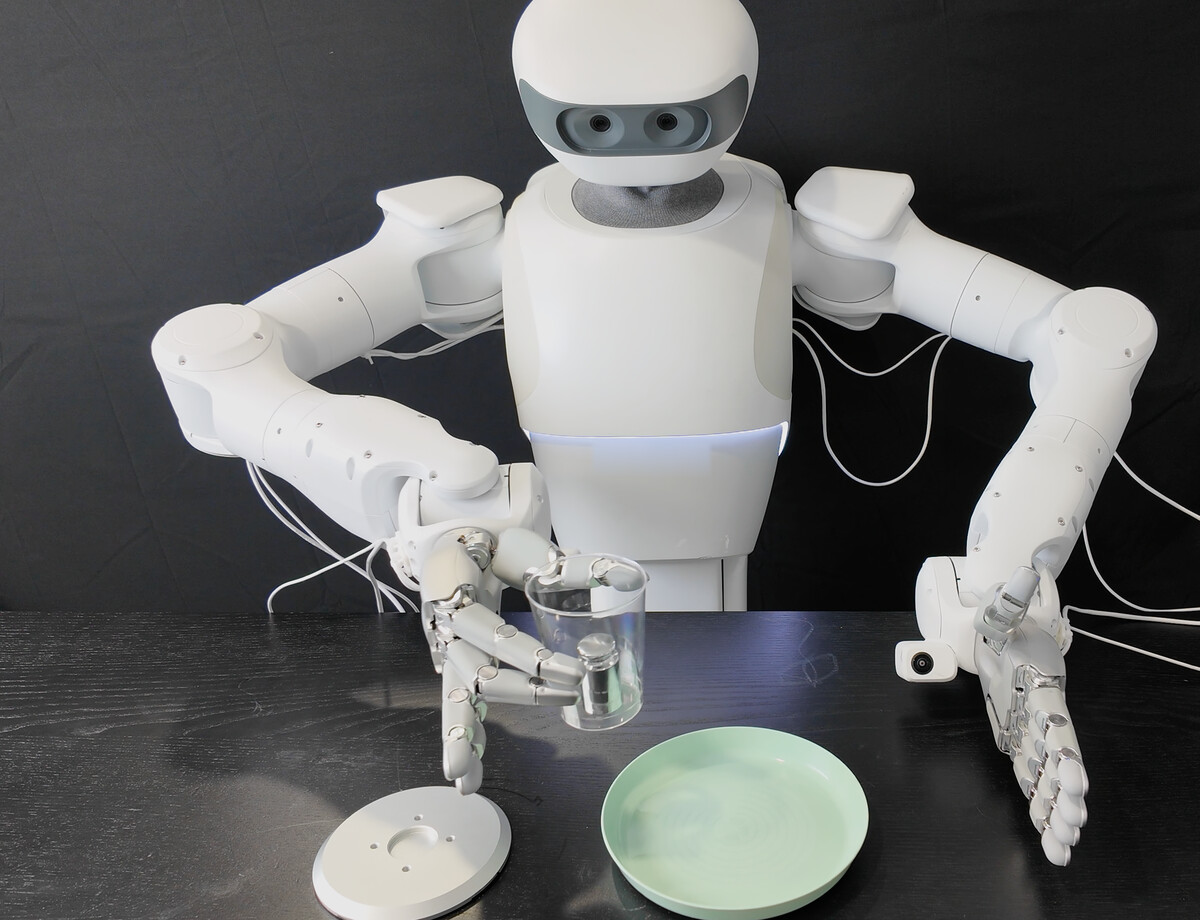}{Carry}{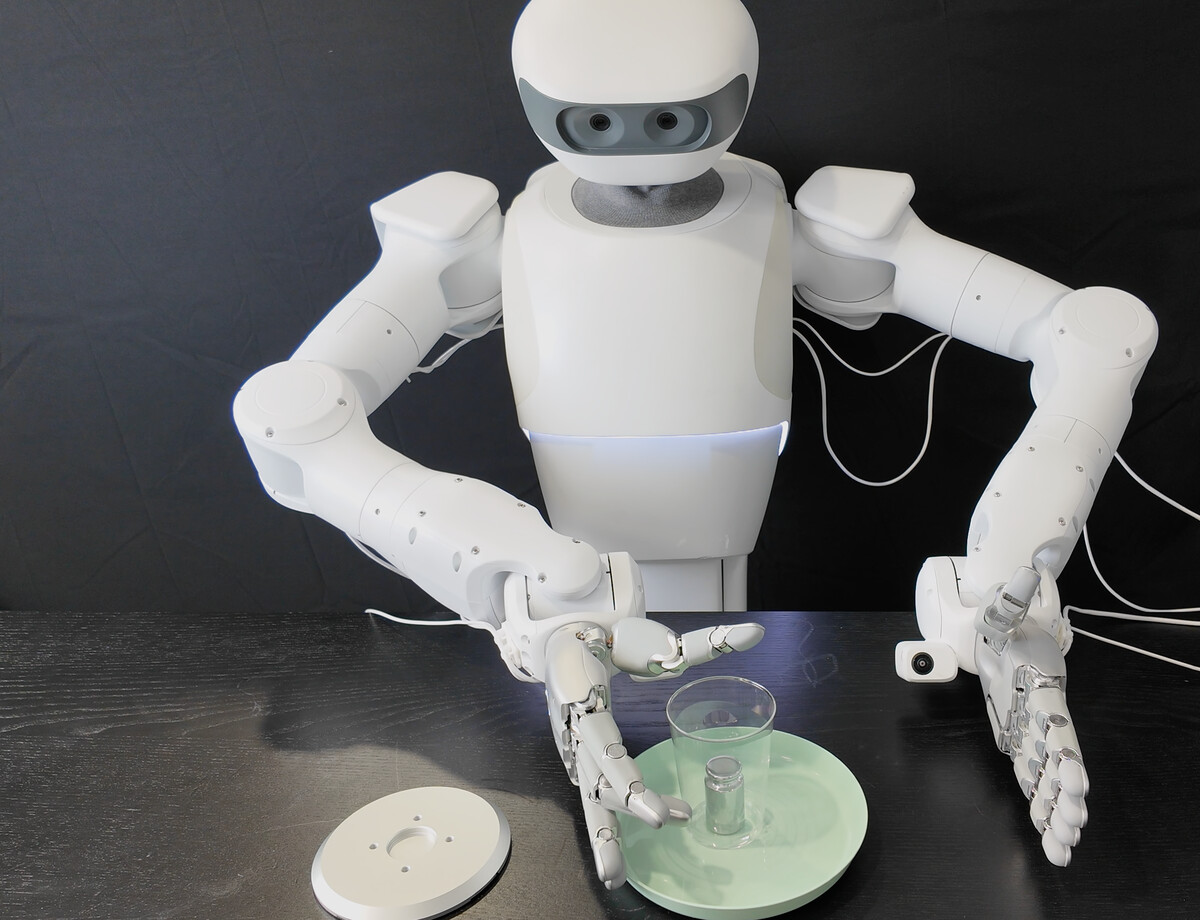}{Release}\hspace{3pt}%
\realcol{Heavy load}{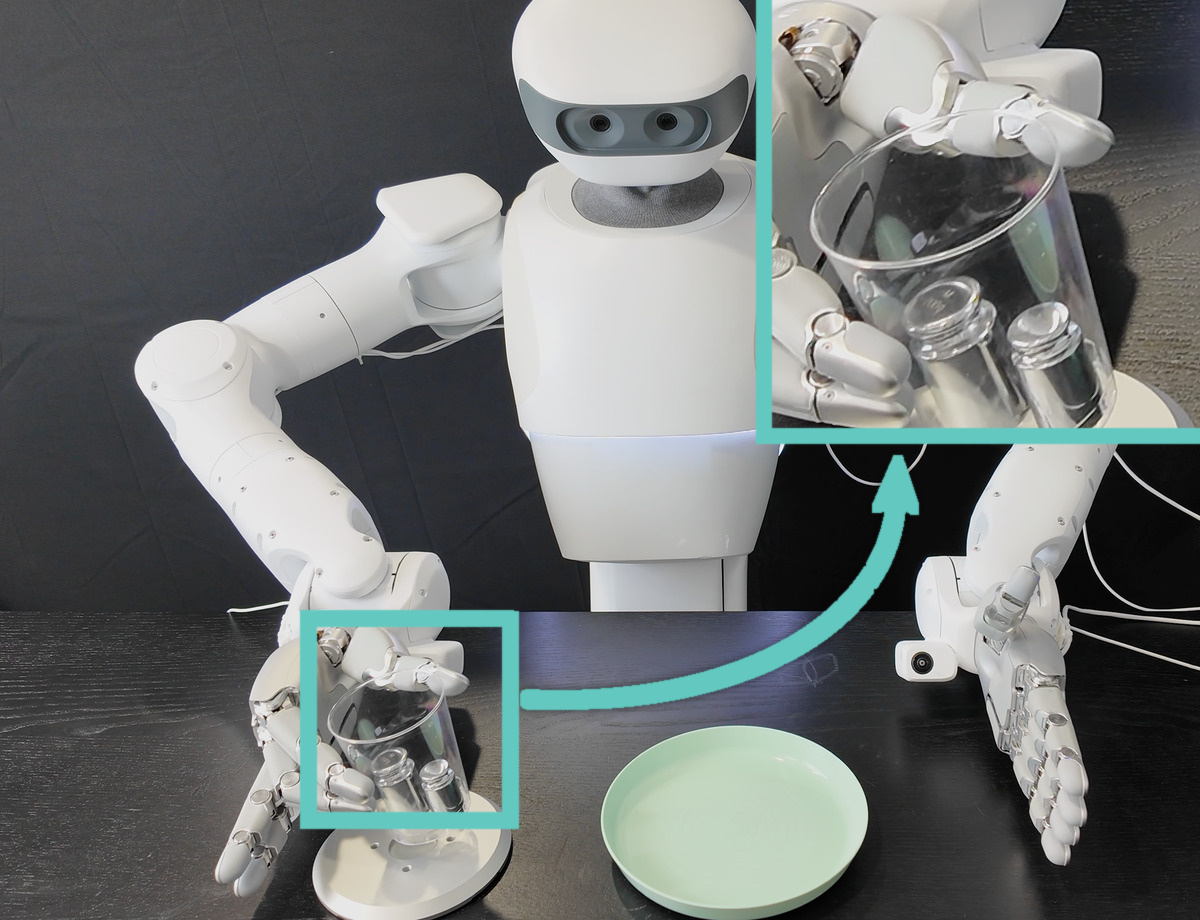}{Grasp}%
{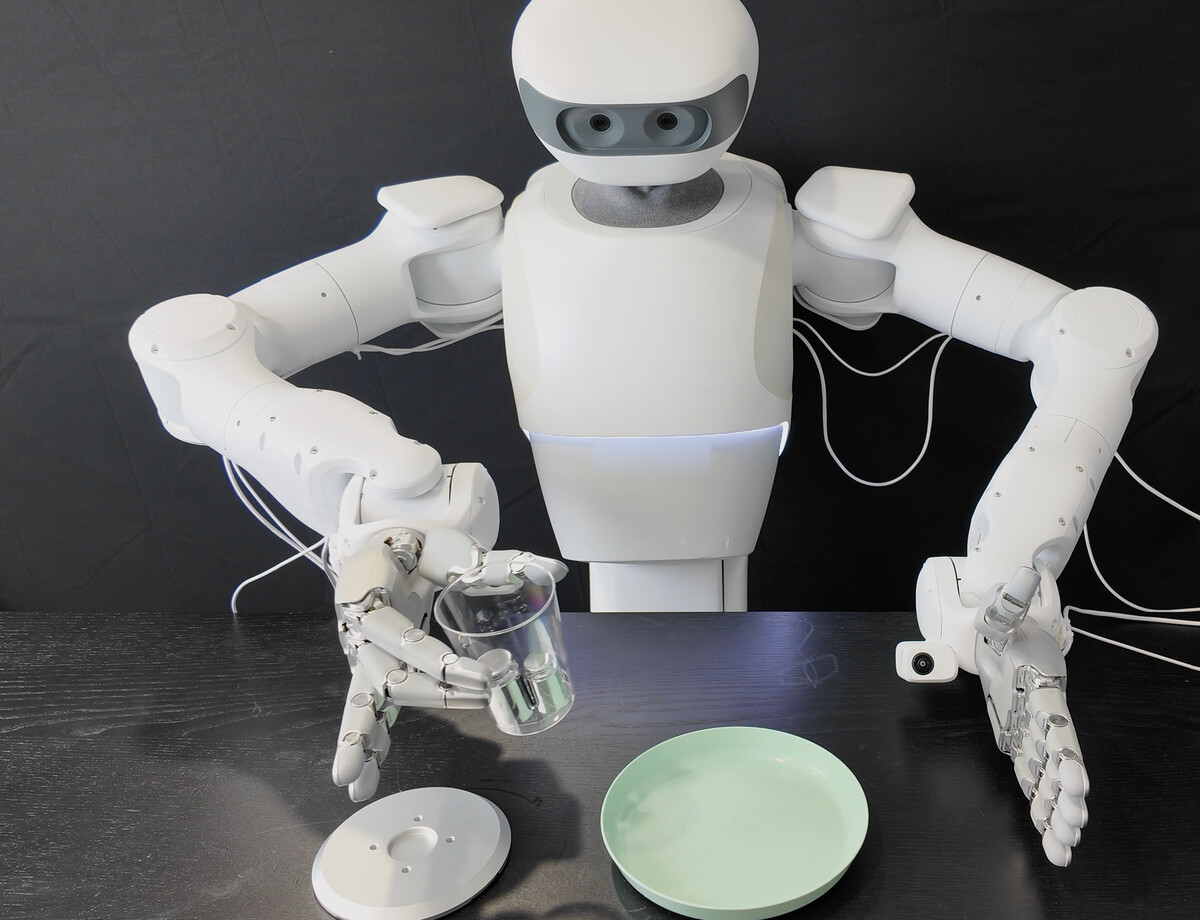}{Carry}{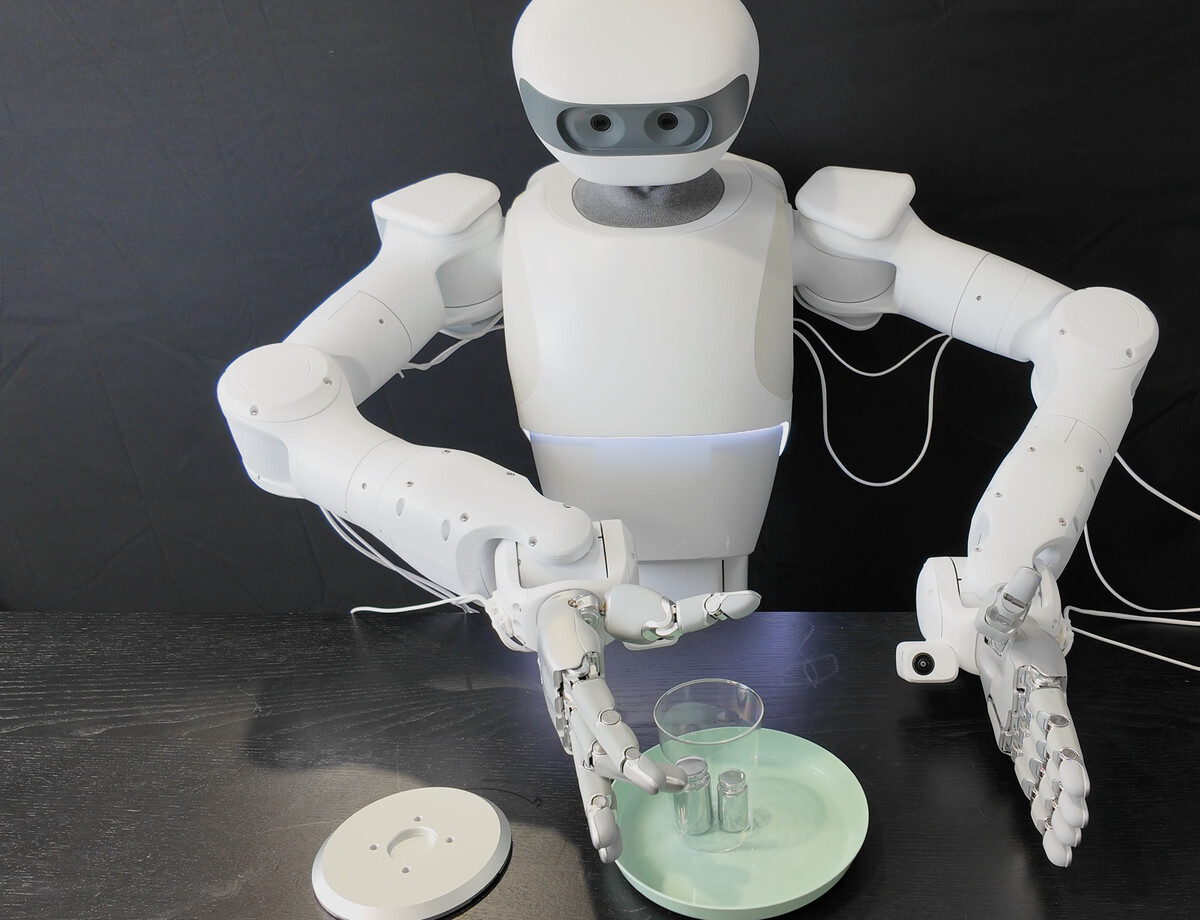}{Release}}\hfill
\realpanel{\realcw}{(c) Success rates}{\includegraphics[width=\realcw]{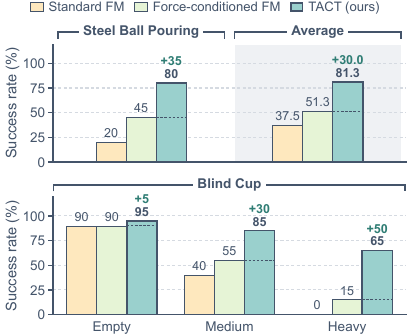}}\par}}
\caption{\textbf{Real-robot experiments.} \textbf{(a)}~\ballpouring. The cup held by the right hand is filled during the hold. \textbf{(b)}~\blindcup. The hand moves a cup with an unknown load onto a plate. \textbf{(c)}~Success rates over \RealTrials{} trials per method and condition. Dashed lines mark the best baseline, and the numbers in teal give the gain of \methodname{} over it in percentage points. The insets magnify the load.}
\label{fig:real}
\end{figure*}

\textbf{Grasp preservation.}\label{sec:res_interface}
When the force condition is steered instead (\condnav), the fingers in contact change in \DerSteerHoldChangesCondNAVVThree{} of \DerSteerHoldNVThree{} holds, against \DerSteerHoldChangesOursVThree{} for \methodname. Its success falls to \DerBoxFourSuccPctCondNAVVThree\%, \DerBoxLeadPpCondNAVVThree\,pp below \methodname{} (95\% CI [\DerBoxLeadLoPpCondNAVVThree, \DerBoxLeadHiPpCondNAVVThree], \cref{tab:ablation}). It rarely drops or breaks the box, but the box turns in the hand (\cref{fig:grasp}). In the example hold, the middle finger joins the grasp under the load and the box keeps turning, whereas \methodname{} holds with the same two fingers throughout. Among the holds that keep the box, the box rotates by more than $15^\circ$ in \DerSteerRotGtFifteenPctCondNAVVThree\%, against \DerSteerRotGtFifteenPctOursVThree\% for \methodname. A force condition is given in newtons, whose range differs between two-finger and three-finger demonstrations, so it also tells the network the grasp mode, whereas the force coordinate ranks the grip force within each grasp mode (\cref{sec:coupling}). As \textbf{H2} states, the force coordinate changes how firmly the hand holds but not how it grasps.

\textbf{Ablations and inference delay.}\label{sec:res_delay}
Without interpolation (\snavonly) or with a fixed $\sq_c$ (\fastonly), the success rate drops by \DerBoxLeadPpSNAVonlyVThree{} and \DerBoxLeadPpFASTonlyVThree\,pp. With 200\,ms added to every inference on \loadcycle, \methodname{} still succeeds in \DerBoxDelayTwoHundredSuccPctOursVThree\% of the episodes, against \DerBoxDelayTwoHundredSuccPctSNAVonlyVThree\% for \snavonly{} ($+\DerBoxDelayLeadPpSNAVonlyVThree$\,pp, 95\% CI [\DerBoxDelayLeadLoPpSNAVonlyVThree, \DerBoxDelayLeadHiPpSNAVonlyVThree]), which supports \textbf{H3}.

\subsection{Real-Robot Results}
\label{sec:res_real}

In real-world tests, \methodname{} is the most reliable method in every condition (\cref{fig:real}(c)). In \ballpouring, it succeeds in \RealPourSuccPctOurs\% of the trials, against \RealPourSuccPctCondFM\% for \condfm{} and \RealPourSuccPctBasicFM\% for \basicfm. In \blindcup, all methods handle the empty cup, but the lead of \methodname{} over \condfm{} grows with the load, from \RealCupEmptyLeadPpCondFM{} to \RealCupMediumLeadPpCondFM{} and \RealCupHeavyLeadPpCondFM\,pp, and \basicfm{} never succeeds with the heavy load. Pooled over the four conditions, \methodname{} succeeds in \RealAllSuccOurs{} of \RealAllTrials{} trials, against \RealAllSuccCondFM{} for \condfm{} ($z=\RealAllZCondFM$, $p<0.001$) and \RealAllSuccBasicFM{} for \basicfm, which confirms \textbf{H1} on the real robot.

\section{Conclusion}
\label{sec:conclusion}

We presented \methodname{}, which controls the grip force of a flow-matching hand policy by tuning its initial noise from touch. Force-indexed noise ties one noise direction to the grip force, and real-time chunk interpolation applies each correction within the current chunk. \methodname{} holds objects with unknown load, friction, and fragility more reliably than all baselines, changing how firmly the hand holds but not how it grasps. We plan to extend the real-robot experiments to further test \textbf{H2} and \textbf{H3}.\label{body:end}%

\bibliographystyle{assets/plainnat}
\bibliography{main}

\appendix
\renewcommand{\topfraction}{0.92}\renewcommand{\dbltopfraction}{0.92}\renewcommand{\bottomfraction}{0.6}
\renewcommand{\textfraction}{0.06}\renewcommand{\floatpagefraction}{0.75}\renewcommand{\dblfloatpagefraction}{0.9}
\setcounter{topnumber}{4}\setcounter{dbltopnumber}{4}\setcounter{bottomnumber}{2}\setcounter{totalnumber}{8}
\makeatletter
\setlength{\@fptop}{0pt}\setlength{\@fpsep}{12pt plus 4pt}\setlength{\@fpbot}{0pt plus 1fil}
\setlength{\@dblfptop}{0pt}\setlength{\@dblfpsep}{12pt plus 4pt}\setlength{\@dblfpbot}{0pt plus 1fil}
\makeatother
\setlength{\dbltextfloatsep}{14pt plus 2pt minus 4pt}
\renewcommand{\arraystretch}{1.08}

\section{Proofs}
\label{app:theory}

This appendix proves the statements that \cref{sec:coupling,sec:fast} refer to. The quantile law is a statement about the marginal flow $\Psiv$ of the minimizing velocity field. It does not cover the approximation error of the trained network.

\subsection{Notation and Assumptions}

Let $\mathcal{F}=\mathcal{F}_{I\mid\bar\ov,m}$ denote the distribution function of the force label $I$ given the context $\bar\ov$ and the grasp mode $m$, and $\mathcal{F}^{-1}(u)=\min\{x\mid\mathcal{F}(x)\ge u\}$, $u\in(0,1)$, its quantile function. As in \cref{sec:coupling}, a demonstrated chunk $\av$ is paired with the initial noise $\zv=\sq\,\uf+\xiv$, where $\sq=\Phi^{-1}(\mathcal{F}(I))$ and $\xiv\sim\mathcal{N}(\mathbf{0},\mathbb{I}_d-\uf\uf^\top)$. The interpolated sample at time $t\in[0,1]$ is $\xv_t=(1-t)\zv+t\av$.
\begin{assumptions}
\item[(A1)] The context $\bar\ov$ is a function of the observation $\ov$, and the grasp mode $m$ and the force label $I$ are functions of the chunk and its context.
\item[(A2)] $\mathcal{F}$ is continuous for almost every $(\bar\ov,m)$.
\item[(A3)] The residual noise $\xiv$ is independent of $(\ov,\av)$.
\item[(A4)] The velocity field minimizes \cref{eq:fm}, that is, $\vv(\xv,t;\ov)=\mathbb{E}[\av-\zv\mid\xv_t=\xv,\ov]$. On $[0,1)$ it is regular enough, for instance locally \textit{Lipschitz} in $\xv$, that its flow and the solution of its continuity equation are unique, and $\Psiv$ is the limit of this flow as $t\to1$.
\end{assumptions}

\subsection{Force Rank Pairing}

\begin{lemma}[Uniqueness]
\label{prop:unique}
Assume (A2). Among all assignments $g(I;\bar\ov,m)$ that increase strictly with the force label $I$ (monotonicity), $\sq=\Phi^{-1}(\mathcal{F}(I))$ is the only one that is standard normal within almost every context and grasp mode (conditional normality), almost everywhere on the support of $I$ given $(\bar\ov,m)$.
\end{lemma}
\begin{proof}
Fix $(\bar\ov,m)$. By (A2) and the probability integral transform, $\mathcal{F}(I)$ is uniform on $(0,1)$, so $\Phi^{-1}(\mathcal{F}(I))$ is standard normal. Conversely, let $g$ be strictly increasing with $g(I)\sim\mathcal{N}(0,1)$. For every $x$ in the support, the events $\{I\le x\}$ and $\{g(I)\le g(x)\}$ coincide, so $\Phi(g(x))=\Pr(g(I)\le g(x))=\Pr(I\le x)=\mathcal{F}(x)$. Hence $g(x)=\Phi^{-1}(\mathcal{F}(x))$ almost everywhere on the support.
\end{proof}

\subsection{Quantile Law}

\begin{quantilelaw}[Quantile law, formal]
Assume (A1) to (A4), and assume that the force coordinate is recoverable, that is, for every $t\in[0,1)$ there is a measurable map $\zeta_t$ with $\sq=\zeta_t(\xv_t,\ov)$ almost surely. Then, for almost every $(\ov,\sq,\xiv)$ under the coupling, the chunk $\hat\av(\sq)=\Psiv(\sq\,\uf+\xiv;\ov)$ satisfies
\begin{equation*}
I(\hat\av(\sq))=\mathcal{F}^{-1}_{I\mid\bar\ov,m}\big(\Phi(\sq)\big),
\end{equation*}
where $m$ is the grasp mode of $\hat\av(\sq)$. For a fixed grasp mode, the right-hand side increases strictly with $\sq$.
\end{quantilelaw}
\begin{proof}
Fix $\ov$ and $\sq$, and let $p_t$ denote the law of $\xv_t$ given $(\ov,\sq)$. By (A1) and (A3), $p_0=\mathcal{N}(\sq\,\uf,\mathbb{I}_d-\uf\uf^\top)$ is the law of $\sq\,\uf+\xiv$, and $p_1=p(\av\mid\ov,\sq)$. The path $p_t$ satisfies the continuity equation with the conditional field $\mathbb{E}[\av-\zv\mid\xv_t=\xv,\ov,\sq]$~\citep{lipman2023flow,tong2024improving}. Since $\sq=\zeta_t(\xv_t,\ov)$, conditioning on $\sq$ adds nothing to $(\xv_t,\ov)$, so this field coincides with the field of (A4) $p_t$-almost everywhere. Hence $p_t$ solves the continuity equation of that field too and, by uniqueness, is the push-forward of $p_0$ by its flow for every $t<1$. Letting $t\to1$, the chunk $\hat\av(\sq)$ is distributed as $p(\av\mid\ov,\sq)$ over $\xiv$. By (A1) and the pairing, every chunk paired with $\sq$ has a force label $I$ with $\mathcal{F}_{I\mid\bar\ov,m}(I)=\Phi(\sq)$ for its grasp mode $m$, so $I=\mathcal{F}^{-1}_{I\mid\bar\ov,m}(\Phi(\sq))$ almost surely. The same holds for $\hat\av(\sq)$ and almost every $\xiv$. Finally, $\mathcal{F}^{-1}$ increases strictly by (A2), as does $\Phi$.
\end{proof}

\begin{remark}[Recoverability]
Along the force axis, the interpolated sample has the component $\uf^\top\xv_t=(1-t)\,\sq+t\,\uf^\top\av$. If $\uf$ is orthogonal to the variation of the demonstrated chunks given the observation, $\uf^\top\av$ depends on $\ov$ alone. The component then increases strictly with $\sq$ for every $t<1$, so $\sq$ is recoverable.
\end{remark}

\subsection{Interpolation Error}

\begin{lemma}[Interpolation error]
\label{prop:interp}
Let $\sq_\ell<\sq_u$ be the force coordinates of two adjacent candidate chunks with spacing $h=\sq_u-\sq_\ell$. If $\sq\mapsto\hat\av(\sq)$ is twice continuously differentiable on $[\sq_\ell,\sq_u]$, which holds for a smooth network and integrator, the linear interpolation $\tilde\av(\sq)$ between the two chunks (\cref{sec:fast}) satisfies, for every $\sq\in[\sq_\ell,\sq_u]$,
\begin{equation*}
\big\|\tilde\av(\sq)-\hat\av(\sq)\big\|\le\frac{h^2}{8}\max_{\sq'\in[\sq_\ell,\sq_u]}\Big\|\frac{\partial^2\hat\av}{\partial\sq^2}(\sq')\Big\|.
\end{equation*}
\end{lemma}
\begin{proof}
The error $\mathbf{e}(\sq)=\tilde\av(\sq)-\hat\av(\sq)$ vanishes at $\sq_\ell$ and $\sq_u$, and its second derivative is $-\partial^2\hat\av/\partial\sq^2$. Hence $\mathbf{e}(\sq)=\int_{\sq_\ell}^{\sq_u}\omega(\sq,\sq')\,\partial^2\hat\av/\partial\sq^2(\sq')\,\mathrm{d}\sq'$ with a weight $\omega\ge0$ that integrates to $(\sq-\sq_\ell)(\sq_u-\sq)/2\le h^2/8$, which gives the bound.
\end{proof}

\section{Implementation Details}
\label{app:details}

\textbf{Simulated tasks.}
The hand is simulated in Isaac Lab~\citep{mittal2025isaaclab}, and a scripted base carries the wrist. Every policy observes proprioception, its previous target, the pose and size of the object, and a phase clock, with simulated sensor noise and latency. \tactilefm{} additionally receives the fingertip readings. Every phase of the 6\,N load in \loadcycle, \steadyload, and \fragileload{} lasts 2\,s after a ramp of 1\,s. An episode succeeds if the box stays in the hand unbroken to the end and keeps its pose within the two limits of \cref{sec:setup} while the load is applied (in \loadcycle, the first time). Each limit is the 90th percentile of the largest deviation in holds without steering on a development set of object instances. A fourth group of \blindbox{} that carries no load is not scored, since the pose is checked under load. Episodes in which the grasp does not form or a safety layer stops the hand count as failures.

\balancesharpa
\textbf{Demonstrations and training.}
A scripted expert collects demonstrations of two-finger and three-finger grasps on boxes of several widths. Its grip force varies from one demonstration to the next but never reacts to touch. All learned policies share these demonstrations, the network (a residual MLP), and the training recipe. The quantile level $q_i$ of \cref{sec:coupling} is estimated from the rank of the force label among the demonstrations of the same grasp mode with the nearest contexts.

\textbf{Controller.}
One set of constants, tuned on the development set and then frozen, serves all steered methods, and every method is tested once on object instances used neither for training nor for tuning. The loads $\hat F_v$ and $\hat F$ are filtered from the resultant contact force, and the friction estimate $\hat\mu$ is lowered only on evidence of slip. Besides the feedback of \cref{eq:snav}, a relaxation rule lowers the force coordinate at a bounded rate once the grip force has exceeded $G_{\mathrm{req}}$ by a margin without slip for a short time. A gentle start for objects declared fragile and caps on the pad forces guard against over-pressure. The steered methods share these safety layers and thus use the declared object class (rigid, fragile, or mixed), which the other methods do not receive. Without the behaviors that depend on this class, the success rate of \methodname{} on the development set changes from \DerBoxDeclaredRefPct\% to \DerBoxDeclaredOffPct\%, so this input does not explain its lead.

\textbf{Policy inference.}
One inference at the five values of the force coordinate takes a median of \DerSolveFamilyMedianMs\,ms on one \DerSolveGpu{} GPU, longer than a control step of \DerControlStepMs\,ms. In simulation, each inference returns after one of the measured times.

\end{document}